\documentclass{article}
\usepackage{iclr2027_conference,times}
\usepackage{amsmath,amsfonts}
\usepackage{xcolor}

\definecolor{darkblue}{RGB}{32,49,154}
\colorlet{modelcolor}{darkblue}

\usepackage[colorlinks, linkcolor=darkblue, urlcolor=darkblue,citecolor=darkblue]{hyperref}
\usepackage{url}
\usepackage{booktabs}
\usepackage{microtype}
\usepackage{wrapfig}
\usepackage{multirow}
\usepackage{xspace}
\usepackage{adjustbox}
\usepackage{graphicx}
\usepackage{subcaption}
\usepackage{enumitem}
\usepackage{amsthm}
\usepackage{amssymb}
\usepackage{float}
\usepackage{colortbl}
\usepackage{cleveref}
\usepackage{makecell}
\usepackage{array}
\usepackage{tabularx}
\usepackage[most]{tcolorbox}

\newtheorem{proposition}{Proposition}
\definecolor{icmlblue}{RGB}{219,238,255}
\newtcolorbox{keyfindingsbox}{%
  enhanced,
  colback=white!95!gray, colframe=modelcolor,
  arc=3pt, boxrule=0.6pt,
  left=8pt, right=8pt, top=4pt, bottom=4pt
}
\newcommand{\model}{\textsc{HyLin}\xspace}
\iclrfinalcopy
\hypersetup{
  pdftitle={HyLin: Modality-Aware Hybrid Attention for Efficient Long-Context Vision–Language Models},
  pdfauthor={Xuerui Qiu, FangZhi Zhong, Shaowei Gu, Jianing Liu, JiaKui Hu, Jiabo Tong, Anjie Hu, Yitong Duan, Bo XU, Guoqi Li}
}

\title{\model: Modality-Aware Hybrid Attention\\
for Efficient Long-Context\\
Vision--Language Models}

\author{%
Xuerui Qiu$^{1,2,3}$\thanks{Equal contribution.}\kern.45em,
FangZhi Zhong$^{1,2,3}$\footnotemark[1]\kern.45em,
Shaowei Gu$^{1,2,3}$, Jianing Liu$^{1,3}$, JiaKui Hu$^{4}$,\\
\textbf{Jiabo Tong$^{1,2,3}$, Anjie Hu$^{3,5}$, Yitong Duan$^{3,6}$, Bo XU$^{1}$, Guoqi Li$^{1}$}\\[2pt]
$^{1}$\,Institute of Automation, Chinese Academy of Sciences\\
$^{2}$\,School of Future Technology, University of Chinese Academy of Sciences\\
$^{3}$\,Zhongguancun Academy, $^{4}$\,Peking University, $^{5}$\,Beihang University\\
$^{6}$\,Zhongguancun Institute of Artificial Intelligence
}

\begin{document}

\maketitle

\begin{abstract}
While large vision-language models scale to ultra-long sequences, the quadratic complexity of softmax attention becomes a severe bottleneck for both multimodal understanding and video generation. Existing inter-layer hybrids retain expensive full-attention layers, uniform intra-layer hybrids ignore modality-specific structure, and sparse video methods often preserve the full KV cache. We argue that efficient attention must combine \emph{global context compression} with \emph{exact token-level retrieval}. Our analysis reveals substantial heterogeneity across modalities, heads, and depth: visual rows are often diffuse and compressible, whereas text rows motivate exact token-level retrieval, and heterogeneous cross-modal mass makes universal replacement unsafe. We therefore propose \model, a \textbf{Hy}brid \textbf{Lin}ear architecture centered on a modality-routed hybrid attention module, HLWA. In replaceable VLM layers, HLWA routes visual queries through a constant-state global Linear Attention stream and applies causal softmax attention over the full text prefix, and then restores multimodal row order. Theory-guided calibration and downstream sensitivity identify high-risk layers, with 25\% retained as full attention. A four-stage curriculum performs operator alignment, layer selection, vision-language distillation, and supervised fine-tuning. For video DiTs, we instantiate the principle of combining global compression with exact retrieval with a distinct bidirectional operator. \model-7B closely tracks its full-attention teacher on numerous benchmarks while delivering $2.1\times$ prefill and $3.6\times$ decode speedup together with $3.4\times$ memory reduction at 64K tokens; the video-DiT variant accelerates HunyuanVideo-13B by $1.94\times$ with competitive VBench quality.
\end{abstract}

\section{Introduction}
\label{sec:intro}

\begin{wrapfigure}[12]{r}{0.44\textwidth}
    \vspace{-14mm}
    \centering
    \includegraphics[width=0.98\linewidth]{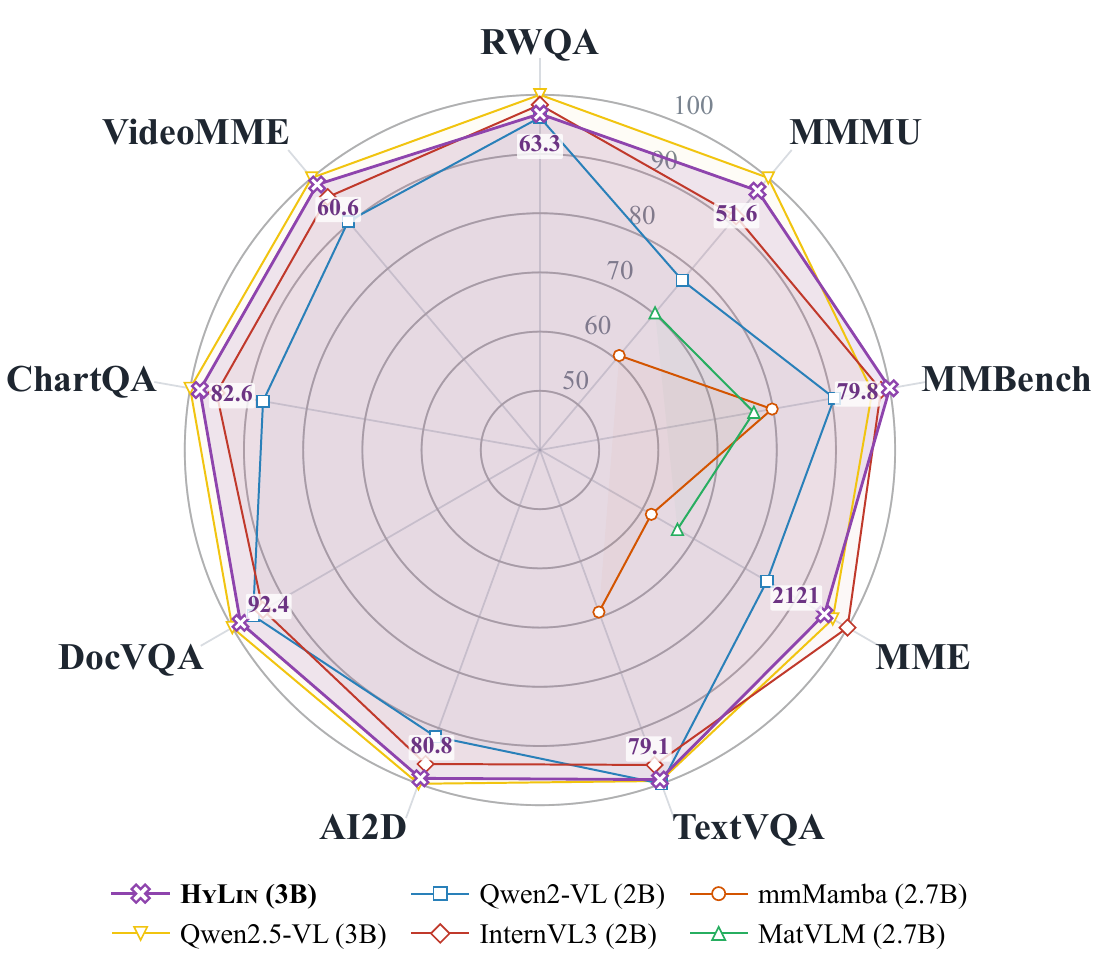}
    \vspace{-3mm}
    \caption{\textbf{VLM benchmark comparisons.}}
    \label{fig:compact-vlm-radar}
    \vspace{-4mm}
\end{wrapfigure}

Vision-Language Models~\citep{qwen2.5vl,Wang2025InternVL35AO,lillavaov} and video diffusion Transformers~\citep{dao2023flashattention2fasterattentionbetter,xi2025sparsevideogenacceleratingvideo} have converged on a Transformer backbone whose self-attention scales quadratically with sequence length. The cost is no longer asymptotic. A single high-resolution image in Qwen2.5-VL~\citep{qwen2.5vl} produces thousands of patches; a short video clip exceeds 256K tokens and 91~GB of memory; video diffusion models manipulate 100K--500K tokens per denoising step. Hour-long understanding and high-resolution generation now hit the same $\mathcal{O}(N^2)$ wall.

Two main hybrid designs have emerged, but both remain limited. Inter-layer
hybrids~\citep{li2025matvlm,ren2025vamba,wang2024longllava} alternate full- and
linear-attention layers, often adopting a 3:1 linear-to-softmax
ratio~\citep{minimax2025minimax01,falcon2025falconh1,moonshot2025kimilinear}.
SpikingBrain~2.0~\citep{pan2026spikingbrain2} interleaves sparse softmax and
sparse linear attention. These designs use the same attention operator for
all tokens within each layer. Intra-layer
hybrids~\citep{lan2025liger,zhanglolcats,dong2024hymba} combine linear and
sliding-window attention, but apply both to the same token sequence,
overlooking the distinct computational needs of visual and textual tokens.
Sparse attention for video
generation~\citep{xi2025sparsevideogenacceleratingvideo,xu2025xattention,qualcomm2025attentionsurgery}
targets a single domain, still materializes the full KV cache, and does not
readily transfer to autoregressive VLMs. To our knowledge, no prior work has
validated a shared hybrid-attention design principle across both VLM
understanding and video diffusion generation.

Our key insight is that attention should be \emph{modality- and layer-aware}.
Our analysis of attention patterns reveals that visual
and textual tokens exhibit distinct yet highly layer-dependent behaviors,
suggesting that no single attention operator is uniformly optimal across the
network. This motivates a selective hybrid design: we apply linear attention
where visual context is sufficiently compressible and exact causal attention over
the text prefix for text queries, while retaining full attention in
layers that require strong cross-modal interaction or long-range retrieval.

\begin{figure*}[t]
    \centering
    \includegraphics[width=0.9\textwidth]{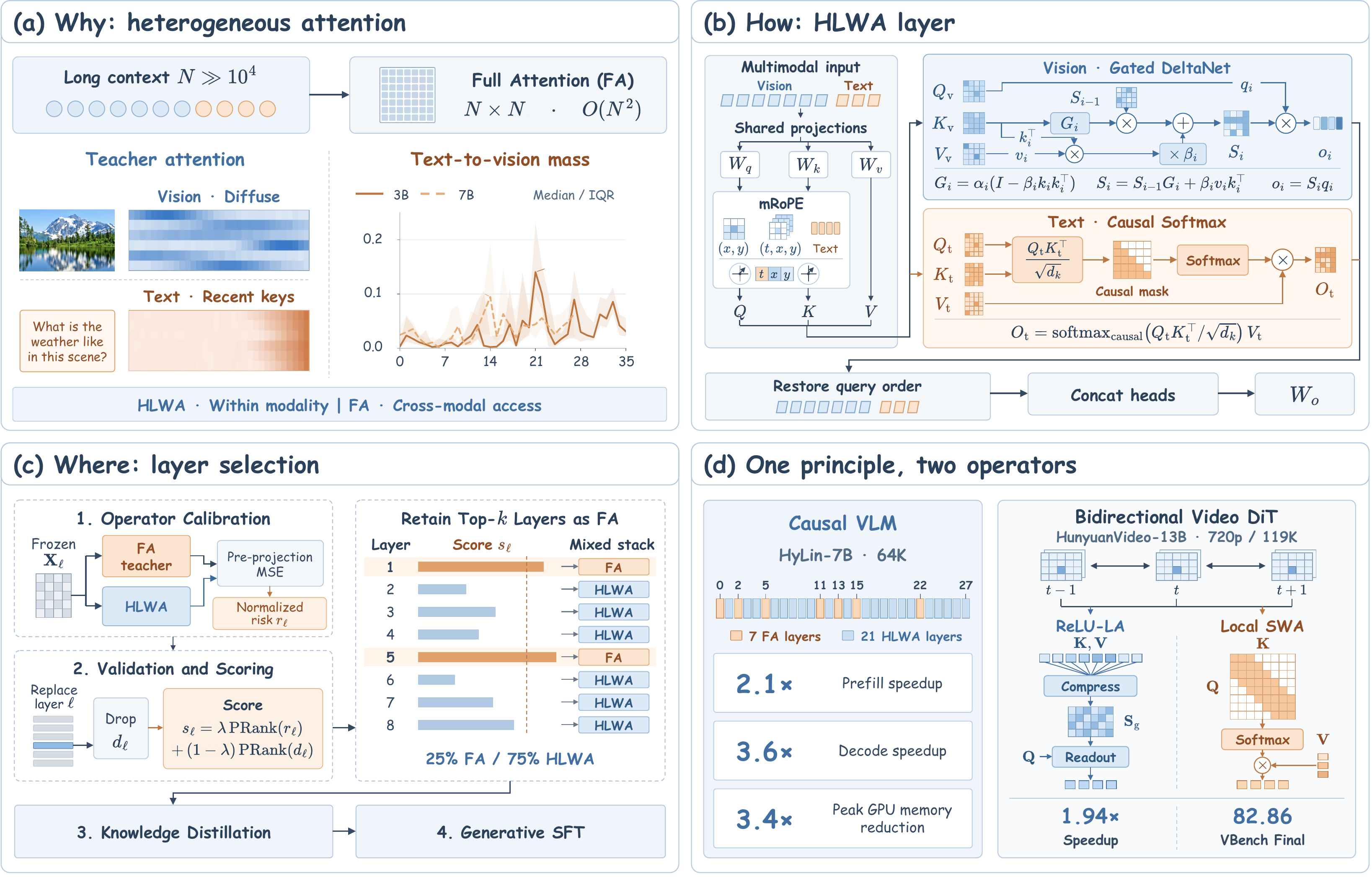}
    \vspace{-1mm}
    \caption{\textbf{Overview of \model.}
(a) Heterogeneous visual, textual, and cross-modal attention patterns motivate modality- and layer-aware routing.
(b) Shared QKV projections and mRoPE feed visual Gated DeltaNet and full-prefix causal text softmax attention, whose outputs are restored to the original query order.
(c) Calibrated operator error and single-layer validation drops select the top-$k$ FA layers, followed by distillation and SFT.
(d) A causal VLM with 25\% FA supports efficient understanding, while a bidirectional DiT combines ReLU linear attention with local softmax attention for video generation.
}
    \label{fig:hero}
    \vspace{-3mm}
\end{figure*}

Our analysis yields two findings that challenge uniform hybridization.
\textbf{(1)} Visual and text queries favor different approximations: diffuse
visual attention is amenable to global state compression, whereas text relies
on exact token-level retrieval across the causal prefix. \textbf{(2)} Replaceability
varies sharply with depth, so a fixed inter-layer ratio cannot determine where
full attention is actually needed. These findings lead to \model
(\textbf{Hy}brid \textbf{Lin}ear attention) and its core VLM operator,
HLWA (Fig.~\ref{fig:hero}). Within each
converted layer, HLWA routes visual queries through Gated
DeltaNet~\citep{yanggated} and text queries through causal softmax attention over the
full text prefix, then restores their original multimodal order. Multimodal RoPE
preserves spatial-temporal geometry. Theoretical certificates motivate the
row-level risk, while teacher calibration and downstream sensitivity determine
which layers retain full attention. A four-stage pipeline then aligns the
selected hybrid student with its full-attention teacher. The principle of combining global compression with exact retrieval extends to bidirectional video
DiTs through a regime-specific combination of bidirectional ReLU Linear
Attention, local attention, and 3D RoPE. As shown in
Fig.~\ref{fig:hero}, \model-7B approaches its full-attention
teacher with \textbf{2.1$\times$} prefill and \textbf{3.6$\times$} decode
speedup together with a \textbf{3.4$\times$} memory reduction at 64K tokens,
while the Video-DiT variant accelerates HunyuanVideo-13B by
\textbf{1.94$\times$} with competitive VBench quality.

\section{Method}
\label{sec:method}

Our method is organized around two questions: \emph{how should full attention
be replaced when visual and text queries exhibit different structures, and
which layers can be converted safely under a fixed compute budget?} We answer
the first with our hybrid attention module, HLWA, which combines
global visual compression with exact full-prefix text retrieval. We answer the
second with calibrated operator risk and downstream sensitivity. Multimodal
positional encoding, a regime-specific Video-DiT extension, and a four-stage
alignment pipeline complete the design.

\subsection{Visual Linear Attention and Causal Text Attention}
\label{sec:heterogeneity}
\label{sec:hlwa}

Uniform attention replacement assumes that all query rows and layers require
the same interaction pattern. Our teacher diagnostics contradict this
assumption: visual rows can be diffuse and low-variance, text rows often
concentrate on recent text keys, and cross-modal mass varies across heads and
depth. This raises our first design question: can a converted layer compress
global visual context while preserving exact retrieval over the full text prefix, without
running both operators over every token? HLWA answers this by routing visual
and text query rows separately. Converted layers perform within-modality
mixing, while retained full-attention layers provide direct cross-modal
interaction.

Let $\mathbf X\in\mathbb R^{N\times d}$ contain $N_{\mathtt{v}}$ visual and $N_{\mathtt{t}}$ text tokens, where $N=N_{\mathtt{v}}+N_{\mathtt{t}}$. We use $H$ heads with per-head query/key dimension $d_{\mathtt{k}}$ and value dimension $d_{\mathtt{v}}$, taking $Hd_{\mathtt{v}}=d$. For analysis, fix layer $l$ and head $h$ and suppress both indices. Writing per-token queries, keys, values, and outputs as column vectors, $\mathbf q_{\mathtt{i}},\mathbf k_{\mathtt{j}}\in\mathbb R^{d_{\mathtt{k}}}$ and $\mathbf v_{\mathtt{j}},\mathbf o_{\mathtt{i}}\in\mathbb R^{d_{\mathtt{v}}}$. For query $i$ with causal key set $\mathcal A_{\mathtt{i}}$, full attention before output projection is
\begin{equation}
    z_{\mathtt{ij}}=\frac{\mathbf q_{\mathtt{i}}^{\top}\mathbf k_{\mathtt{j}}}{\sqrt{d_{\mathtt{k}}}},
    \quad
    p_{\mathtt{ij}}=\frac{\exp(z_{\mathtt{ij}})}
    {\sum_{\mathtt{r}\in\mathcal A_{\mathtt{i}}}\exp(z_{\mathtt{ir}})},
    \quad
    \mathbf o^{\mathrm{FA}}_{\mathtt{i}}
    =\sum_{\mathtt{j}\in\mathcal A_{\mathtt{i}}}p_{\mathtt{ij}}\mathbf v_{\mathtt{j}}.
    \label{eq:full-attention-row}
\end{equation}

\paragraph{Global visual compression with Linear Attention.}
\label{sec:visual-la}

Diffuse visual attention suggests that pairwise retrieval is often redundant
in low-risk layers. For the fixed head, we inherit
$\mathbf W_{\mathtt{q}},\mathbf W_{\mathtt{k}}\in\mathbb R^{d\times d_{\mathtt{k}}}$
and $\mathbf W_{\mathtt{v}}\in\mathbb R^{d\times d_{\mathtt{v}}}$, yielding
$\mathbf Q=\mathbf X\mathbf W_{\mathtt{q}},\mathbf K=\mathbf X\mathbf W_{\mathtt{k}}\in\mathbb R^{N\times d_{\mathtt{k}}}$ and
$\mathbf V=\mathbf X\mathbf W_{\mathtt{v}}\in\mathbb R^{N\times d_{\mathtt{v}}}$,
whose $i$-th rows are $\mathbf q_{\mathtt{i}}^\top,\mathbf k_{\mathtt{i}}^\top$, and $\mathbf v_{\mathtt{i}}^\top$.
Their visual submatrices satisfy
$\mathbf Q_{\mathtt{v}},\mathbf K_{\mathtt{v}}\in\mathbb R^{N_{\mathtt{v}}\times d_{\mathtt{k}}}$
and $\mathbf V_{\mathtt{v}}\in\mathbb R^{N_{\mathtt{v}}\times d_{\mathtt{v}}}$.
HLWA applies
\begin{equation}
    \mathbf O^{\mathrm{LA}}_{\mathtt{v}}
    =
    \operatorname{Linear}
    \left(
    \mathbf Q_{\mathtt{v}},
    \mathbf K_{\mathtt{v}},
    \mathbf V_{\mathtt{v}}
    \right)
    \in\mathbb R^{N_{\mathtt{v}}\times d_{\mathtt{v}}}.
    \label{eq:visual-la}
\end{equation}
Our default VLM mixer is Gated DeltaNet~\citep{yanggated}; we also evaluate
Mamba-2, GLA, and HGRN. These operators summarize the visual sequence in a
fixed-size state and require
$\mathcal O(N_{\mathtt{v}}d_{\mathtt{v}}d_{\mathtt{k}})$ computation rather
than pairwise visual attention. Their representative updates and readouts are
listed in Appendix Table~\ref{tab:rule}.

We first derive compression diagnostics for a teacher attention row on
its full legal key set, then apply them to attention conditioned on visual
keys in Appendix~\ref{app:visual-routing-bridge}. We use a second-order
expansion of LogSumExp and Softmax about the row mean. Let $\mathbf z=(z_{\mathtt{j}})_{\mathtt{j}=1}^{n}\in\mathbb R^n$ collect the logits of one row, with $n=|\mathcal A_{\mathtt{i}}|$,
$\operatorname{LSE}(\mathbf z)=\log\sum_{\mathtt{j}} e^{z_{\mathtt{j}}}$,
$\bar z=n^{-1}\sum_{\mathtt{j}}z_{\mathtt{j}}$, and
$\delta_{\mathtt{j}}=z_{\mathtt{j}}-\bar z$. A second-order expansion around the row mean gives
\begin{equation}
\begin{split}
    J(\mathbf z)
    &:=
    \operatorname{LSE}(\mathbf z)-\bar z-\log n =
    \log\!\left(\frac{1}{n}\sum_{\mathtt{j}=1}^{n}e^{\delta_{\mathtt{j}}}\right)
    =
    \frac{1}{2}\operatorname{Var}_{\mathbf u}(\mathbf z)
    +\mathcal O(\|\boldsymbol\delta\|_\infty^3).
    \label{eq:lse-taylor}
\end{split}
\end{equation}
Restoring the row index and using
$\nabla_{\mathbf z}\operatorname{LSE}(\mathbf z)=\operatorname{Softmax}(\mathbf z)$,
the same expansion gives the first-order approximation
$p_{\mathtt{ij}}^{(1)}=(1+\delta_{\mathtt{ij}})/n_{\mathtt{i}}$ and
$\mathbf o_{\mathtt{i}}^{(1)}
=\sum_{\mathtt{j}\in\mathcal A_{\mathtt{i}}}
p_{\mathtt{ij}}^{(1)}\mathbf v_{\mathtt{j}}$.

\begin{proposition}[Centered-Softmax linearization]
\label{prop:centered-softmax}
Let $\rho_{\mathtt{i}}=\max_{\mathtt{j}\in\mathcal A_{\mathtt{i}}}
|\delta_{\mathtt{ij}}|$ be the centered-logit radius. Let
$D_{\mathtt{i}}=\operatorname{diam}
\{\mathbf v_{\mathtt{j}}:\mathtt{j}\in\mathcal A_{\mathtt{i}}\}$ be the
value diameter.
Then
\begin{equation}
    \left\|
    \mathbf o_{\mathtt{i}}^{\mathrm{FA}}
    -
    \mathbf o_{\mathtt{i}}^{(1)}
    \right\|_2
    \leq
    \frac{D_{\mathtt{i}}}{2}\rho_{\mathtt{i}}^2.
    \label{eq:centered-softmax-output}
\end{equation}
\end{proposition}

Appendix~\ref{app:theory} gives the centered key--value state form of
$\mathbf o_{\mathtt{i}}^{(1)}$ and the proof. Together with the non-local
entropy-deficit certificate below, this serves as a compression diagnostic on
a specified key set rather than a direct guarantee for a particular learned LA
operator, so every candidate is still validated against measured LA error.

\begin{table*}[t]
\centering
\begin{subtable}[t]{0.48\textwidth}
\centering
\caption{Attention routing and mixing.}
\label{tab:hlwa_mini_ablation}
\setlength{\tabcolsep}{2.2pt}
\renewcommand{\arraystretch}{1.04}
\scriptsize
\begin{tabularx}{\linewidth}{@{}l>{\centering\arraybackslash}Xc@{}}
\toprule
\textbf{Variant}
& \textbf{Composition}
& \textbf{Avg. QA} $\uparrow$ \\
\midrule
LA only
& V-LA / T-LA               & 56.6 \\
SWA only
& V-SWA / T-SWA               & 58.6 \\
Intra-layer
    & LA$+$SWA                     & 60.6 \\
Inter-layer
    & LA / SWA                       & 60.0 \\
\rowcolor{icmlblue}
\textbf{Modality-aware (ours)}
    & \mbox{\textbf{V-LA / T-softmax}}
    & \textbf{71.8} \\
\bottomrule
\end{tabularx}
\end{subtable}
\hfill
\begin{subtable}[t]{0.47\textwidth}
\centering
\caption{Multimodal RoPE.}
\label{tab:rope_mini_ablation}
\setlength{\tabcolsep}{2.2pt}
\renewcommand{\arraystretch}{1.04}
\scriptsize
\begin{tabularx}{\linewidth}{@{}>{\raggedright\arraybackslash}Xcc@{}}
\toprule
\textbf{Variant}
& \textbf{Avg. QA} $\uparrow$
& \textbf{VideoMME} $\uparrow$ \\
\midrule
NoPE                         & 71.2 & 48.5 \\
Text-only RoPE               & 72.8 & 49.6 \\
Vision-only RoPE             & 75.8 & 52.5 \\
Flattened 1D RoPE            & 74.0 & 50.4 \\
\rowcolor{icmlblue}
\textbf{Multimodal RoPE}
                              & \textbf{77.8} & \textbf{54.4} \\
\bottomrule
\end{tabularx}
\end{subtable}
\par\vspace{1.5mm}
\begin{subtable}[t]{0.47\textwidth}
\centering
\caption{Retained full-attention ratio.}
\label{tab:fa_ratio_ablation}
\setlength{\tabcolsep}{2.2pt}
\renewcommand{\arraystretch}{1.04}
\scriptsize
\begin{tabularx}{\linewidth}{@{}>{\raggedright\arraybackslash}Xcc@{}}
\toprule
\textbf{FA layers (ratio)}
& \textbf{Avg. QA} $\uparrow$
& \textbf{VideoMME} $\uparrow$ \\
\midrule
4 / 36 (11\%)                 & 71.8 & 49.8 \\
\rowcolor{icmlblue}
\textbf{9 / 36 (25\%)}
                              & \textbf{77.8} & \textbf{54.4} \\
18 / 36 (50\%)               & 78.5 & 55.0 \\
27 / 36 (75\%)              & 79.0 & 55.3 \\
\bottomrule
\end{tabularx}
\end{subtable}
\hfill
\begin{subtable}[t]{0.47\textwidth}
\centering
\caption{Visual linear-attention operator.}
\label{tab:la_variant_ablation}
\setlength{\tabcolsep}{2.2pt}
\renewcommand{\arraystretch}{1.04}
\scriptsize
\begin{tabularx}{\linewidth}{@{}>{\raggedright\arraybackslash}Xcc@{}}
\toprule
\textbf{Variant}
& \textbf{Avg. QA} $\uparrow$
& \textbf{VideoMME} $\uparrow$ \\
\midrule
GLA~\citep{gla}               & 76.8 & 52.3 \\
Mamba-2~\citep{mamba2}        & 77.2 & 52.9 \\
HGRN~\citep{HGRN}             & 76.4 & 51.9 \\
\rowcolor{icmlblue}
\textbf{GDN}~\citep{yanggated}
                              & \textbf{77.8} & \textbf{54.4} \\
\bottomrule
\end{tabularx}
\end{subtable}
\caption{\textbf{Ablation studies of HLWA.} (a) Routing and mixing;
(b) positional encoding; (c) retained FA ratio; (d) visual mixer.
In the modality-aware variant, text softmax attention covers the full causal
text prefix; SWA denotes the sliding-window operators in the comparison variants.
Avg.\ QA averages ChartQA, AI2D, and MMBench. The available training
settings are summarized in Appendix~\ref{app:selector-controls}.}
\label{tab:hlwa_architecture_checks}
\vspace{-2mm}
\end{table*}

\begin{proposition}[Entropy-deficit certificate for global compression]
\label{prop:entropy-deficit}
Let $n_{\mathtt{i}}=|\mathcal A_{\mathtt{i}}|$,
$\mathbf p_{\mathtt{i}}\in\Delta^{n_{\mathtt{i}}-1}$,
$D_{\mathtt{i}}=\max_{\mathtt{j},\mathtt{k}\in\mathcal A_{\mathtt{i}}}\|\mathbf v_{\mathtt{j}}-\mathbf v_{\mathtt{k}}\|_2$,
$H(\mathbf p_{\mathtt{i}})=-\sum_{\mathtt{j}}p_{\mathtt{ij}}\log p_{\mathtt{ij}}$, and
$\Delta_{\mathtt{i}}=\log n_{\mathtt{i}}-H(\mathbf p_{\mathtt{i}})$. If
$\bar{\mathbf v}_{\mathtt{i}}=n_{\mathtt{i}}^{-1}\sum_{\mathtt{j}\in\mathcal A_{\mathtt{i}}}\mathbf v_{\mathtt{j}}\in\mathbb R^{d_{\mathtt{v}}}$, then
\begin{equation}
    \left\|\mathbf o^{\mathrm{FA}}_{\mathtt{i}}
    -\bar{\mathbf v}_{\mathtt{i}}\right\|_2
    \leq
    D_{\mathtt{i}}\min\!\left\{1,\sqrt{\frac{\Delta_{\mathtt{i}}}{2}}\right\}.
    \label{eq:entropy-bound}
\end{equation}
\end{proposition}

The proof is in Appendix~\ref{app:theory}. These certificates characterize
compression on a specified key set; they do not justify deleting cross-modal
keys. For a visual query, let $\boldsymbol\mu_i^V$ and
$\boldsymbol\mu_i^T$ be the teacher's conditional value means over legal
visual and text keys, and let $\tau_i^{v\to t}$ be its attention mass on
text keys. For a nonempty visual key set and the actual visual-only output
$\mathbf o_i^{\mathrm{LA}}$, the triangle inequality gives
\begin{equation}
    \|\mathbf o_i^{\mathrm{FA}}-\mathbf o_i^{\mathrm{LA}}\|_2
    \leq \tau_i^{v\to t}\|\boldsymbol\mu_i^T-\boldsymbol\mu_i^V\|_2
    +\|\boldsymbol\mu_i^V-\mathbf o_i^{\mathrm{LA}}\|_2.
    \label{eq:visual-routing-bound}
\end{equation}
The first term measures omitted text access; the second measures visual
compression. Appendix~\ref{app:visual-routing-bridge} defines the
conditional distributions, gives the exact vector decomposition, and
reapplies both certificates within the visual key set. For layer selection,
we directly measure the realized visual replacement error:
\begin{equation}
    \epsilon^{\mathrm{LA}}_{\mathtt{i}}
    =
    \left\|
    \mathbf o^{\mathrm{LA}}_{\mathtt{i}}
    -
    \mathbf o^{\mathrm{FA}}_{\mathtt{i}}
    \right\|_2,
    \qquad i\in\mathcal V,
    \label{eq:visual-la-error}
\end{equation}
as the visual component of the layer risk, capturing both cross-modal
omission and compression.

\paragraph{Text attention.}
\label{sec:text-prefix}

We apply causal softmax attention over the full text prefix. For text query
$i$, the retained key set contains every causally legal text key,
\[
    \mathcal P_{\mathtt{i}}^t=\mathcal A_{\mathtt{i}}\cap\mathcal T,
    \qquad
    n_{\mathtt{i}}^t=|\mathcal P_{\mathtt{i}}^t|.
\]
Visual keys are excluded, and $n_{\mathtt{i}}^t$ is the visible causal prefix
length rather than a tunable window: even when attention favors recent tokens,
older text keys are never truncated. Using the inherited projections and logits from
Eq.~\eqref{eq:full-attention-row}, the text output is
\begin{equation}
    \mathbf o^{\mathrm{text}}_{\mathtt{i}}
    =
    \sum_{\mathtt{j}\in\mathcal P_{\mathtt{i}}^t}
    \frac{\exp(z_{\mathtt{ij}})}
    {\sum_{\mathtt{r}\in\mathcal P_{\mathtt{i}}^t}\exp(z_{\mathtt{ir}})}
    \mathbf v_{\mathtt{j}},
    \qquad i\in\mathcal T.
    \label{eq:text-prefix}
\end{equation}
Stacking these outputs gives $\mathbf O_{\mathtt{t}}^{\mathrm{text}}\in\mathbb R^{N_{\mathtt{t}}\times d_{\mathtt{v}}}$ per head ($\mathbf O_{\mathtt{t}}$ in Fig.~\ref{fig:hero}b).
At fixed head dimensions, the text branch requires $\mathcal O(N_{\mathtt{t}}^2)$
prefill and an $\mathcal O(N_{\mathtt{t}})$ KV cache, whereas fixed-window SWA uses $\mathcal O(WN_{\mathtt{t}})$ prefill and an $\mathcal O(W)$ cache that drops older text context. During
autoregressive decoding, the text prefix and KV cache grow as new text
tokens are appended, with each query attending to the full available text
prefix. At retained FA layers, text tokens also attend to
causally available visual keys and values; within HLWA, they do not read the
visual state.

\paragraph{Modality-wise reassembly.}

Unlike additive hybrids that evaluate LA and SWA on the same query rows, HLWA
assigns exactly one operator to each modality. It restores the visual-LA and
text-attention rows to their original query positions and concatenates the $H$
heads. Denoting this operation by $\operatorname{Reassemble}$ and using the shared projection
$\mathbf W_{\mathtt{o}}\in\mathbb R^{Hd_{\mathtt{v}}\times d}$, the output is
\begin{equation}
    \mathbf Y_{\mathtt{l}}^{\mathrm{HLWA}}=\operatorname{Reassemble}\!\left(\mathbf O^{\mathrm{LA}}_{\mathtt{v}},\mathbf O^{\mathrm{text}}_{\mathtt{t}}\right)\mathbf W_{\mathtt{o}}\in\mathbb R^{N\times d}.
    \label{eq:hlwa-reassembly}
\end{equation}
Retained FA layers introduce visual information into text representations
by attending over the legal multimodal context. The residual stream carries
these representations through subsequent HLWA layers, which perform visual
mixing and text refinement within their respective modalities.
Consecutive HLWA layers therefore process visually conditioned text
representations without new direct visual retrieval. The default 3B model
retains 25\% FA layers, selected as described in \S\ref{sec:layer-selection}.

\begin{figure}[!t]
    \centering
    \includegraphics[width=0.9\linewidth]{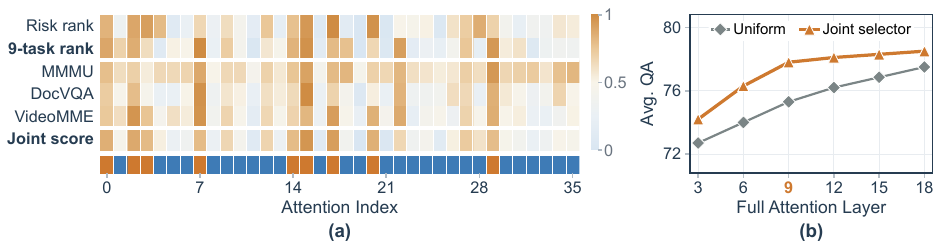}
    \vspace{-3mm}
    \caption{\textbf{Layer-selection diagnostics in \model-3B.}
    (a) Layer-wise signals and Top-9 routing across $0$-based attention indices $0$--$35$ (orange: FA; blue: HLWA).
    (b) Comparison of Uniform and joint selection at full attention layers.
    Avg.\ QA averages ChartQA, AI2D, and MMBench.}
    \label{fig:layer-selection}
\end{figure}

\paragraph{Multimodal RoPE.}
\label{sec:rope}

Linearizing visual interactions should not discard their spatial-temporal
geometry. We apply Multimodal RoPE to queries and keys \emph{after} the linear
projections and \emph{before} the mixer, and leave values unrotated. Visual
coordinates are $(x,y)\in\mathbb Z^2$ for image patches and
$(t,x,y)\in\mathbb Z^3$ for video patches, while text follows the standard
mRoPE coordinates. Splitting the $d_{\mathtt{k}}$ rotary dimensions across the
video axes gives
\begin{equation}
    \mathbf R(\mathbf c)
    =
    \operatorname{diag}
    \left(
    \mathbf R_{\mathtt{t}}(t),
    \mathbf R_{\mathtt{h}}(x),
    \mathbf R_{\mathtt{w}}(y)
    \right)
    \in\mathbb R^{d_{\mathtt{k}}\times d_{\mathtt{k}}},
    \label{eq:rope-3d}
\end{equation}
with the temporal block omitted for images. The RoPE identity
$\mathbf R(\mathbf c_{\mathtt{i}})^\top\mathbf R(\mathbf c_{\mathtt{j}})
=\mathbf R(\mathbf c_{\mathtt{j}}-\mathbf c_{\mathtt{i}})$
makes visual logits depend on relative spatial-temporal displacement.

Table~\ref{tab:hlwa_architecture_checks} ablates routing, positional encoding,
retained-FA ratio, and visual mixers under a shared Qwen2.5-VL-3B initialization
and training budget. Panel~(a) retains 4/36 FA layers (${\approx}11\%$) for
cross-modal access and uses GDN for all LA branches: Intra-layer combines LA and
SWA in each converted layer, Inter-layer alternates them across layers, and HLWA
routes visual queries to LA and text queries to full-prefix causal softmax.
Panels~(b)--(d) vary single factors around the default 25\% (9/36) FA setting,
where Multimodal RoPE and GDN reach 77.8 Avg.\ QA and 54.4 VideoMME under joint
selection, with smaller further gains at 18 or 27 FA layers.

\paragraph{Bidirectional video attention.}
\label{sec:dit-hlwa}
The causal VLM operator cannot be copied unchanged to Video DiTs: all latent
tokens are visual, denoising is bidirectional, and global aggregation, local
fusion, and layer setup differ from the VLM's modality split, Gated DeltaNet
recurrence, and 25\% retained-FA setting. What transfers is the principle of
pairing global linear compression with exact retrieval—realized here by
applying bidirectional ReLU linear attention and local SWA in parallel across
all visual tokens. For
$\mathbf q_{\mathtt{i}},\mathbf k_{\mathtt{i}}\in\mathbb R^{d_{\mathtt{k}}}$ and
$\mathbf v_{\mathtt{i}}\in\mathbb R^{d_{\mathtt{v}}}$, let
$\phi=\operatorname{ReLU}$,
$\phi_{\mathtt{R},\mathtt{i}}(\mathbf a)=\mathbf R_{\mathtt{3D}}(\mathbf c_{\mathtt{i}})\phi(\mathbf a)$,
$\mathbf S_{\mathtt{g}}=\sum_{\mathtt{j}}\phi_{\mathtt{R},\mathtt{j}}(\mathbf k_{\mathtt{j}})\mathbf v_{\mathtt{j}}^\top\in\mathbb R^{d_{\mathtt{k}}\times d_{\mathtt{v}}}$, and
$\mathbf z_{\mathtt{g}}=\sum_{\mathtt{j}}\phi(\mathbf k_{\mathtt{j}})\in\mathbb R^{d_{\mathtt{k}}}$. The global output is
\begin{equation}
    \mathbf o_{\mathtt{i}}^{\mathrm{bi\text{-}LA}}=\frac{\mathbf S_{\mathtt{g}}^\top\phi_{\mathtt{R},\mathtt{i}}(\mathbf q_{\mathtt{i}})}{\phi(\mathbf q_{\mathtt{i}})^\top\mathbf z_{\mathtt{g}}+\varepsilon_{\mathtt{LA}}}\in\mathbb R^{d_{\mathtt{v}}}.
    \label{eq:dit-linear}
\end{equation}
All tokens contribute to $\mathbf S_{\mathtt{g}}$ while SWA preserves exact
local interactions; VLM-specific bounds
(Propositions~\ref{prop:centered-softmax}--\ref{prop:hlwa-error}) apply only to
the causal VLM, with DiT normalization and training detailed in
Appendix~\ref{app:dit-details}.

\begin{keyfindingsbox}
\begin{itemize}[leftmargin=1.5em,itemsep=0.35em,topsep=0.35em]
    \item \textbf{Preserve multimodal geometry.}
    At the default 25\% FA setting, Multimodal RoPE outperforms the tested
    reduced positional schemes within the HLWA architecture.

    \item \textbf{Combine GDN with retained FA layers.}
    GDN is the strongest tested visual mixer at 25\% retained FA; increasing
    the FA budget yields smaller further gains under the same ablation
    training.
\end{itemize}
\end{keyfindingsbox}
\vspace{-2mm}

\begin{figure}[t]
    \centering
    \includegraphics[width=0.9\linewidth]{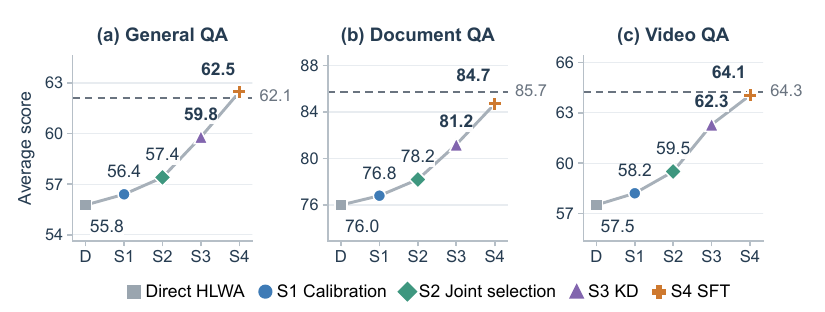}
    \vspace{-3mm}
    \caption{\textbf{Progressive recovery across the \model pipeline (3B).}
    Equal-weight means over (a) General QA (MMMU, MMBench, MMStar), (b) Document
    QA (ChartQA, TextVQA, DocVQA), and (c) Video QA (MVBench, VideoMME); dashed
    lines mark the FA teacher. D (pre-calibration) and S1 (Stage-1 calibrated)
    retain a fixed 25\% (9/36) FA budget before Stage-2 joint selection.}
    \label{fig:stage-recovery}
\end{figure}

\subsection{Error-Guided Calibration and Layer Selection}
\label{sec:layer-selection}

Even a strong replacement operator should not be applied uniformly across
depth, as the same error can be benign in one layer and damaging in another.
Under a fixed FA budget, we identify layers requiring exact attention by
separating local operator fidelity from downstream sensitivity. Visual
replacement error combines omitted text access and visual compression, whereas
text rows omit visual keys while retaining all legal text keys. Visual- and
text-row errors act on disjoint rows so their squared norms add at the layer
level, while the two terms within a visual row need not be orthogonal.

\begin{proposition}[HLWA layer-error decomposition]
\label{prop:hlwa-error}
Fix the teacher input, attention mask, and inherited projections for one
layer. For each text query, let
$\mathcal R_{\mathtt{i}}=\mathcal A_{\mathtt{i}}\setminus\mathcal P_{\mathtt{i}}^t$,
$\tau_{\mathtt{i}}=\sum_{\mathtt{j}\in\mathcal R_{\mathtt{i}}}p_{\mathtt{ij}}$, and
$\boldsymbol\mu^P_{\mathtt{i}},\boldsymbol\mu^R_{\mathtt{i}}\in\mathbb R^{d_{\mathtt{v}}}$
be the retained and omitted value means. For each head, set
$e_{\mathtt{i}}=u_{\mathtt{i}}=\epsilon_{\mathtt{i}}^{\mathrm{LA}}$ for $\mathtt{i}\in\mathcal V$, and
$e_{\mathtt{i}}=\tau_{\mathtt{i}}\|\boldsymbol\mu^R_{\mathtt{i}}-\boldsymbol\mu^P_{\mathtt{i}}\|_2$,
$u_{\mathtt{i}}=\tau_{\mathtt{i}}D_{\mathtt{i}}$ for $\mathtt{i}\in\mathcal T$, with both text terms zero when $\tau_{\mathtt{i}}=0$.
Let $\Delta\mathbf O_{\mathtt{l}}
=\mathbf O_{\mathtt{l}}^{\mathrm{HLWA}}-\mathbf O_{\mathtt{l}}^{\mathrm{FA}}
\in\mathbb R^{N\times Hd_{\mathtt{v}}}$. Then
\begin{equation}
    \mathcal E_{\mathtt{l}}:=\|\Delta\mathbf O_{\mathtt{l}}\|_{\mathtt{F}}^2=\sum_{\mathtt{h}}\sum_{\mathtt{i}}e_{\mathtt{i}}^2\leq\mathcal U_{\mathtt{l}}:=\sum_{\mathtt{h}}\sum_{\mathtt{i}}u_{\mathtt{i}}^2.
    \label{eq:hlwa-error}
\end{equation}
The shared output projection scales this squared error by at most
$\|\mathbf W_{\mathtt{o}}\|_2^2$.
\end{proposition}

The proof is in Appendix~\ref{app:theory}. Since the text branch retains all legal text
keys, $\mathcal R_{\mathtt{i}}=\mathcal A_{\mathtt{i}}\cap\mathcal V$ contains
only omitted visual keys: the text-row error measures cross-modal omission
rather than truncation of the text prefix.
Because $\mathcal U_{\mathtt{l}}$ still depends on the learned visual-LA error,
every candidate is calibrated against the frozen teacher.

\paragraph{Stage 1: Layer-wise output calibration.}
\label{sec:stage1}
Each candidate receives the same teacher hidden states
$\mathbf X_{\mathtt{l}}\in\mathbb R^{N\times d}$. We copy the pretrained projections and optimize only the new LA parameters by mean pre-projection MSE. On calibration set $\mathcal C$, the normalized realized risk and its
calibration-dependent upper bound are
\begin{equation}
    r_{\mathtt{l}}:=\mathbb E_{\mathbf X\sim\mathcal C}\!\left[\frac{\mathcal E_{\mathtt{l}}}{\|\mathbf O_{\mathtt{l}}^{\mathrm{FA}}\|_{\mathtt{F}}^2+\varepsilon_{\mathtt{r}}}\right]\leq\mathcal R_{\mathtt{l}}^{\mathrm{th}}:=\mathbb E_{\mathbf X\sim\mathcal C}\!\left[\frac{\mathcal U_{\mathtt{l}}}{\|\mathbf O_{\mathtt{l}}^{\mathrm{FA}}\|_{\mathtt{F}}^2+\varepsilon_{\mathtt{r}}}\right].
    \label{eq:calibration-risk}
\end{equation}
The upper bound $\mathcal R_{\mathtt{l}}^{\mathrm{th}}$ is semi-empirical:
its visual term uses measured replacement error, while its text term uses
the attention-mass and value-diameter bound. These quantities describe a
single replacement at fixed teacher inputs; they do not guarantee network
stability when multiple layers are converted simultaneously.

\paragraph{Stage 2: Full-attention layer selection.}
\label{sec:stage2}
Let $\mathcal M^{\mathrm{FA}}$ denote the teacher and
$\mathcal M^{(\mathtt{l})}$ replace only layer $l$ with its calibrated
HLWA candidate. We measure downstream sensitivity on nine validation
benchmarks $\mathcal B_{\mathrm{sel}}$ (including MMMU, DocVQA, and VideoMME)
using the relative drops in their higher-is-better scores $m_b$:
\begin{equation}
    \delta_{\mathtt{l}}^{(b)}:=\left[\frac{m_b(\mathcal M^{\mathrm{FA}})-m_b(\mathcal M^{(\mathtt{l})})}{m_b(\mathcal M^{\mathrm{FA}})+\varepsilon_{\mathtt{d}}}\right]_+,\qquad d_{\mathtt{l}}:=\frac{1}{|\mathcal B_{\mathrm{sel}}|}\sum_{b\in\mathcal B_{\mathrm{sel}}}\delta_{\mathtt{l}}^{(b)}.
    \label{eq:validation-drop}
\end{equation}
where $[x]_+=\max(x,0)$ clips negative drops to zero, and relative
normalization makes metrics with different scales comparable. We combine
$d_{\mathtt{l}}$ with the realized operator risk $r_{\mathtt{l}}$ as
\begin{equation}
    s_{\mathtt{l}}=\lambda\,\operatorname{PRank}(r_{\mathtt{l}})+(1-\lambda)\,\operatorname{PRank}(d_{\mathtt{l}}).
    \label{eq:layer-importance}
\end{equation}
with $\lambda\in[0,1]$. For $\mathbf x\in\{\mathbf r,\mathbf d\}$,
$\operatorname{PRank}$ uses ascending ranks across all $L>1$ candidate
layers, assigning average ranks to ties:
\begin{equation}
    \operatorname{PRank}(x_{\mathtt{l}})
    =\frac{
        \sum_{\mathtt{j}\ne\mathtt{l}}\mathbf{1}[x_{\mathtt{j}}<x_{\mathtt{l}}]
        +\tfrac{1}{2}\sum_{\mathtt{j}\ne\mathtt{l}}\mathbf{1}[x_{\mathtt{j}}=x_{\mathtt{l}}]
    }{L-1},
    \label{eq:percentile-rank}
\end{equation}
where $\mathbf 1[\cdot]$ is the indicator function. The resulting ranks
lie in $[0,1]$, with larger values indicating greater replacement risk.
Joint uses $\lambda=0.6$ and retains the $k$ highest-scoring layers as FA,
breaking score ties in favor of smaller $0$-based layer indices. This ranking
allocates direct cross-modal interaction to the most sensitive layers before
end-to-end alignment in Stages~3--4.
Figure~\ref{fig:layer-selection}(a) visualizes the selection signals, and
Appendix~\ref{app:selector-controls} compares Joint with Uniform,
Bound-only, Realized-only, and Benchmark-only under the same 9/36 FA-layer
budget and 3M-example direct-SFT protocol. Joint achieves 77.8 Avg.\ QA
and 54.4 VideoMME, both 1.3 points above Benchmark-only.

\paragraph{Stage 3: Knowledge distillation.}
\label{sec:stage3}
The assembled hybrid student is then aligned to the frozen full-attention
teacher at the output distribution. Writing \(f_{\mathtt{orig}}\) and
\(f_{\mathtt{hybrid}}\) for the teacher's and student's next-token
distributions over target text positions, we optimize
\begin{equation}
    \mathcal L_{\mathtt{KD}}
    =
    D_{\mathtt{KL}}\!\left(
    f_{\mathtt{orig}}(\mathbf X)
    \,\Vert\,
    f_{\mathtt{hybrid}}(\mathbf X)
    \right).
\end{equation}

\paragraph{Stage 4: Generative finetuning.}
\label{sec:stage4}
We then unfreeze both branches and optimize next-token prediction over target
text positions. For interleaved layouts, the visual context
$\mathbf H_{\mathtt{v}}^{(\mathtt{i})}$ includes only visual tokens that are
legal under the causal mask for target position $i$; future visual tokens are
never exposed. Writing $\mathbf H_{\mathtt{v}}^{(\mathtt{i})}$ for that
position-wise legal context,
\begin{equation}
    \mathcal L_\mathtt{SFT}
    =
    -\frac{1}{|\mathcal T_{\mathtt{target}}|}
    \sum_{\mathtt{i}\in\mathcal T_{\mathtt{target}}}
    \log P\!\left(X_{\mathtt{i}}\mid X_{<\mathtt{i}},\mathbf H_{\mathtt{v}}^{(\mathtt{i})}\right).
\end{equation}

In Figure~\ref{fig:stage-recovery}(a--c), pre-selection checkpoints D and S1
retain a fixed 25\% (9/36) FA budget to keep cross-modal pathways active before
S2 applies the joint top-$k$ mask, while S3--S4 restore model-level
compatibility and task accuracy; because Stages 2--4 alter both architecture
and training, the curve characterizes the cumulative pipeline rather than
isolating each module under a matched token budget.

\begin{keyfindingsbox}
\begin{itemize}[leftmargin=1.5em,itemsep=0.35em,topsep=0.35em]
    \item \textbf{Local fidelity is not downstream sensitivity.}
    Operator error and task degradation capture complementary failure modes;
    joint Top-$k$ routing spends exact attention where either failure is
    costly and converts the remainder to HLWA.
\end{itemize}
\end{keyfindingsbox}
\vspace{-1mm}

\section{Experiments}
\label{sec:experiments}

\subsection{Experimental Setup}
\label{sec:setup}

We apply \model to Qwen2.5-VL-3B/7B ~\citep{qwen2.5vl}, retaining their
vision encoders and native dynamic-resolution support. The main VLMs are trained on 32 NVIDIA A800 GPUs with BF16 precision
using 15M multimodal training examples. Runtime efficiency profiling
uses 8 NVIDIA A800 GPUs (\S\ref{sec:efficiency}).
Architectural ablations use direct SFT on a 3M-example
image instruction subset of LLaVA-OneVision-1.5-Instruct,
following the protocol described in
Appendix~\ref{app:selector-controls}.
Detailed per-stage training hyperparameters and the full
evaluation benchmark list are provided in
Appendix~\ref{app:training-details}.

\begin{table*}[t]
\centering
\caption{\textbf{Image-understanding results.} Best linear/hybrid results are
in \textbf{bold}.}
\vspace{-2mm}
\label{tab:und_img}
\begin{adjustbox}{max width=0.95\linewidth}
\begin{tabular}{@{}lc c cccc c ccc c cccc @{}}
\toprule
\multirow{2}{*}{\textbf{Model}} & \multirow{2}{*}{\textbf{\# Params}} & & \multicolumn{4}{c}{\textbf{General}} & & \multicolumn{3}{c}{\textbf{Visual QA}} & & \multicolumn{4}{c}{\textbf{Document}} \\
\cmidrule(lr){4-7} \cmidrule(lr){9-11} \cmidrule(lr){13-16}
 & & & \textbf{MMMU} & \textbf{MME} & \textbf{MMB} & \textbf{MMStar} & & \textbf{AI2D} & \textbf{ChartQA} & \textbf{TextVQA} & & \textbf{DocVQA} & \textbf{InfoVQA} & \textbf{OCRBench} & \textbf{RWQA} \\ \midrule

\multicolumn{16}{c}{\textit{Smaller LMMs ($\leq$4B)}} \\
\midrule
Mono-InternVL-1.5~\citep{luo2024mono_internvl} & 1.8B & & 39.1 & - & 64.0 & - & & 67.4 & 72.2 & 73.7 & & 81.7 & 47.9 & 801 & - \\
DeepSeek-VL~\citep{lu2024deepseekvl} & 2B & & 32.2 & 1532 & 64.6 & - & & 51.5 & - & 57.8 & & - & - & - & - \\
MiniCPM-V~\citep{yao2024minicpm} & 4B & & 51.2 & 2167.7 & 79.1 & 59.0 & & 80.9 & 73.0 & 81.4 & & 94.0 & 67.0 & 862 & 66.0 \\
InternVL3~\citep{Zhu2025InternVL3EA} & 2B & & 48.6 & 2221.2 & 78.6 & 60.7 & & 78.7 & 80.2 & 77.0 & & 88.3 & 66.1 & 835 & 64.3 \\
Qwen2-VL~\citep{wang2024qwen2vl} & 2B & & 41.1 & 1872.0 & 72.2 & 48.0 & & 74.7 & 73.5 & 79.7 & & 90.1 & 65.5 & 809 & 62.9 \\
Qwen2.5-VL~\citep{qwen2.5vl} & 3B & & 53.1 & 2157.0 & 77.4 & 55.9 & & 81.6 & 84.0 & 79.3 & & 93.9 & 77.1 & 797 & 65.4 \\
\midrule

\multicolumn{16}{c}{\textit{Smaller Linear LMMs ($\leq$4B)}} \\
\midrule
VL-Mamba~\citep{qiao2024vlmamba} & 3B & & - & 1369.6 & 57.0 & - & & - & - & 48.9 & & - & - & - & - \\
Cobra~\citep{zhao2024cobra} & 3.5B & & - & - & - & - & & - & - & 58.2 & & - & - & - & - \\
mmMamba-Hybrid~\citep{liao2025multimodal} & 2.7B & & 32.3 & 1371.1 & 63.7 & - & & - & - & 55.1 & & - & - & - & - \\
MatVLM~\citep{li2025matvlm} & 2.7B & & 37.3 & 1484.1 & 61.2 & - & & - & - & - & & - & - & - & - \\
\rowcolor{icmlblue}
\textbf{\model} & \textbf{3B} & & \textbf{51.6} & \textbf{2121.0} & \textbf{79.8} & \textbf{56.0} & & \textbf{80.8} & \textbf{82.6} & \textbf{79.1} & & \textbf{92.4} & \textbf{74.8} & \textbf{807} & \textbf{63.3} \\
\midrule

\multicolumn{16}{c}{\textit{Larger LMMs ($>$4B)}} \\
\midrule
LLaVA-1.5~\citep{liu2023improved} & 7.4B & & 32.4 & 1510.7 & 64.3 & - & & - & - & - & & - & - & - & - \\
MiniCPM-V2.6~\citep{yao2024minicpm} & 8B & & - & 2348.4 & 78.0 & 57.5 & & 82.1 & 82.4 & 80.1 & & 90.8 & - & 852 & 65.0 \\
LLaVA-SI~\citep{lillavaov} & 7B & & 47.3 & 2109 & 81.7 & 60.9 & & 81.6 & 78.8 & 78.5 & & 86.9 & 65.3 & 622 & 65.5 \\
Qwen2-VL~\citep{wang2024qwen2vl} & 7B & & 54.1 & 2326.8 & 80.7 & 60.7 & & 83.0 & 83.0 & 84.3 & & 94.5 & 76.5 & 866 & 70.1 \\
Qwen2.5-VL~\citep{qwen2.5vl} & 7B & & 58.6 & 2347.0 & 82.6 & 63.9 & & 83.9 & 87.3 & 84.9 & & 95.7 & 82.6 & 864 & 68.5 \\
\rowcolor{icmlblue}
\textbf{\model} & \textbf{7B} & & \textbf{54.1} & \textbf{2243.0} & \textbf{83.4} & \textbf{63.9} & & \textbf{82.1} & \textbf{85.7} & \textbf{82.7} & & \textbf{94.2} & \textbf{80.3} & \textbf{865} & \textbf{68.0} \\
\bottomrule
\end{tabular}
\end{adjustbox}
\end{table*}

\begin{table*}[t]
    \centering
    \caption{\textbf{Video-understanding results.} Best linear/hybrid results are
    in \textbf{bold}.}
    \vspace{-2mm}
    \label{tab:und_video}
    \begin{adjustbox}{max width=0.95\linewidth}
    \begin{tabular}{@{}lc c ccc c c @{}}
    \toprule
    \textbf{Model} & \textbf{\# Params} & & \textbf{MVBench} & \textbf{LongVideoBench} & \textbf{MLVU} & \textbf{VideoMME} & \textbf{LVBench} \\ \midrule
    \multicolumn{8}{c}{\textit{Smaller Video LMMs ($\leq$4B)}} \\
    \midrule
    Qwen2-VL~\citep{wang2024qwen2vl} & 2B & & 63.2 & - & - & 55.6 & - \\
    Qwen2.5-VL~\citep{qwen2.5vl} & 3B & & 67.0 & 54.2 & 68.2 & 61.5 & 43.3 \\
    InternVL3~\citep{Zhu2025InternVL3EA} & 2B & & 70.4 & 55.4 & 64.2 & 58.9 & - \\
    \midrule
    
    \multicolumn{8}{c}{\textit{Smaller Linear Video LMMs ($\leq$4B)}} \\
    \midrule
    AuroraLong~\citep{xu2025auroralong} & 2B & & 53.2 & - & 52.7 & - & - \\
    \rowcolor{icmlblue}
    \textbf{\model} & \textbf{3B} & & \textbf{67.5} & \textbf{52.7} & \textbf{67.6} & \textbf{60.6} & \textbf{43.1} \\
    \midrule
    
    \multicolumn{8}{c}{\textit{Larger Video LMMs ($>$4B)}} \\
    \midrule
    LLaVA-OneVision~\citep{lillavaov} & 7B & & 56.7 & 56.3 & 64.7 & 58.2 & - \\
    LLaVA-Video~\citep{zhang2025llavavideo} & 7B & & 58.6 & 58.2 & 70.8 & 63.3 & - \\
    Video-XL~\citep{shu2025videoxl1} & 7B & & 55.3 & 50.7 & 64.9 & 55.5 & - \\
    Qwen2-VL~\citep{wang2024qwen2vl} & 7B & & 67.0 & - & - & 63.3 & - \\
    Qwen2.5-VL~\citep{qwen2.5vl} & 7B & & 69.6 & 56.0 & 70.2 & 65.1 & 45.3 \\
    \midrule
    
    \multicolumn{8}{c}{\textit{Larger Linear Video LMMs ($>$4B)}} \\
    \midrule
    Vamba~\citep{ren2025vamba} & 10B & & 60.4 & \textbf{55.9} & 65.9 & 57.8 & - \\
    LongLLaVA~\citep{wang2024longllava} & 52B & & 64.6 & 53.5 & - & 53.8 & - \\
    \rowcolor{icmlblue}
    \textbf{\model} & \textbf{7B} & & \textbf{70.2} & 54.1 & \textbf{69.9} & \textbf{63.9} & \textbf{45.0} \\
    \bottomrule
    \end{tabular}
    \end{adjustbox}
    \end{table*}
    
\subsection{Main Results}
\paragraph{Image Understanding.}
\label{sec:main_image}
\model maintains competitive performance across 11 image-understanding
benchmarks with 25\% full-attention layers (Table~\ref{tab:und_img}).
After conversion and training, the 3B model exceeds the released
Qwen2.5-VL-3B teacher on OCRBench (807 vs.\ 797) and MMBench-V1.1
(79.8 vs.\ 77.4), while scoring lower on MMMU and MME.

\paragraph{Video Understanding.}
\label{sec:main_video}
With 25\% full-attention layers, \model-3B stays within one point of its
teacher on MVBench, MLVU, and VideoMME (Table~\ref{tab:und_video}).
\model-7B outperforms Video-XL-7B on all four shared benchmarks and
Vamba-10B on three, while trailing Vamba on LongVideoBench.
In single-GPU capacity tests (one A800 80\,GB), \model processes 512 frames
without OOM, whereas the teacher fits at 256 frames and OOMs at 512; larger
frame budgets also improve VideoMME accuracy
(Appendix~\ref{app:videomme-frame-scaling}).
\begin{table*}[t]
\centering
\caption{\textbf{Video-generation results} across attention-acceleration
methods on HunyuanVideo-13B.}
\vspace{-2mm}
\label{tab:main_video}
\begin{adjustbox}{max width=0.95\linewidth}
\begin{tabular}{@{}l c cc c cccccc @{}}
\toprule
\multirow{2}{*}{\textbf{Method}} & & \multicolumn{2}{c}{\textbf{Efficiency}} & & \multicolumn{6}{c}{\textbf{VBench}$\uparrow$} \\
\cmidrule(lr){3-4} \cmidrule(lr){6-11}
& & \textbf{Latency}$\downarrow$ & \textbf{Speedup}$\uparrow$ & & \makecell{\textbf{Quality}\\\textbf{Score}} & \makecell{\textbf{Semantic}\\\textbf{Score}} & \makecell{\textbf{Final}\\\textbf{Score}} & \makecell{\textbf{Imaging}\\\textbf{Quality}} & \makecell{\textbf{Aesthetic}\\\textbf{Quality}} & \makecell{\textbf{Subject}\\\textbf{Consist.}} \\ \midrule

\multicolumn{11}{c}{\textit{HunyuanVideo-13B (Text-to-Video, 720P, \#Tokens 119K)}} \\
\midrule
FlashAttention-3~\citep{shah2024flashattention3fastaccurateattention} & & 945s & 1.00$\times$ & & 85.34 & 72.17 & 82.71 & 67.97 & 64.63 & 94.22 \\
CLEAR~\citep{liu2024clearconvlikelinearizationrevs} & & 2567s & 0.37$\times$ & & 84.41 & 74.20 & 82.37 & 68.35 & 63.75 & 93.63 \\
Swin~\citep{liu2021swintransformerhierarchicalvision} & & 762s & 1.24$\times$ & & 80.91 & 71.35 & 79.00 & 62.22 & 51.01 & 91.74 \\
STA~\citep{chen2025sta} & & 527s & 1.79$\times$ & & 84.63 & 73.83 & 82.47 & 68.39 & 64.18 & 94.75 \\
SVG~\citep{xi2025sparsevideogenacceleratingvideo} & & 495s & 1.91$\times$ & & 84.14 & 71.37 & 81.59 & 65.07 & 64.63 & 92.12 \\
SVG2~\citep{yang2025sparsevideogen2acceleratevideo} & & 411s & 2.30$\times$ & & 84.94 & 71.87 & 82.33 & 66.97 & 64.13 & 94.22 \\
\rowcolor{icmlblue}
\textbf{\model} & & \textbf{486s} & \textbf{1.94$\times$} & & \textbf{85.17} & \textbf{73.62} & \textbf{82.86} & \textbf{68.24} & \textbf{64.41} & \textbf{94.38} \\
\bottomrule
\end{tabular}
\end{adjustbox}
\end{table*}

\paragraph{Video Generation.}
\label{sec:main_gen}
On HunyuanVideo-13B at 720p with 119K tokens, our bidirectional DiT
variant (\S\ref{sec:dit-hlwa}) achieves the highest VBench Final score
among the evaluated methods (82.86; Table~\ref{tab:main_video}).
It reduces latency from 945\,s to 486\,s ($1.94\times$) relative to FA3,
with a similar Quality score and a higher Semantic score.
Compared with the fastest baseline, SVG2, it gains 0.53 Final-score
points at an additional cost of 75\,s.
Figure~\ref{fig:end_vis} shows qualitative examples.

\begin{figure*}[t]
    \centering
    \includegraphics[width=0.97\textwidth]{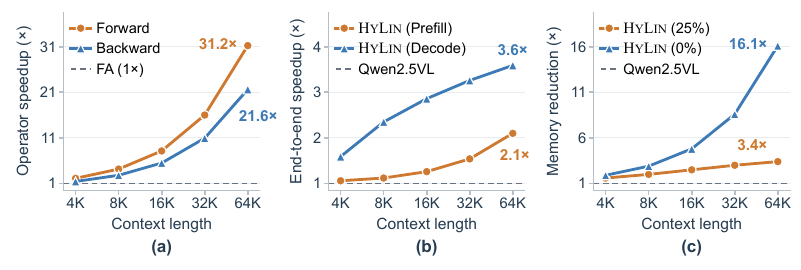}
    \vspace{-3mm}
    \caption{\textbf{Speed and memory comparison.}
Profiling on 8 NVIDIA A800 GPUs relative to full-attention baselines:
(a) HLWA forward/backward speedups;
(b) \model-7B end-to-end prefill/decode speedups;
(c) GPU memory reductions with 25\% and 0\% retained FA layers.}
    \label{fig:speedup-comparison}
\end{figure*}
\subsection{Runtime Efficiency Analysis}
\label{sec:efficiency}
Figure~\ref{fig:speedup-comparison} profiles 4K--64K contexts on 8 NVIDIA
A800 GPUs. At 64K, HLWA achieves $31.2\times$ forward and $21.6\times$
backward operator speedups over full attention. Against full-attention
Qwen2.5-VL, \model achieves $2.1\times$ prefill and $3.6\times$ decode
speedups, with $3.4\times$ lower peak memory at 25\% retained FA
($16.1\times$ at 0\%). At fixed head dimensions, HLWA uses a fixed-size visual state and a full
causal text KV cache, requiring $\mathcal O(N_{\mathtt{t}})$ cache memory
and $\mathcal O(N_{\mathtt{t}}^2)$ text-prefill cost. Retained FA layers
still require $\mathcal O(N)$ cache memory and $\mathcal O(N^2)$ prefill,
where $N=N_{\mathtt{v}}+N_{\mathtt{t}}$. The asymptotic complexity is
unchanged, and efficiency gains depend on the visual/text token composition.

\section{Conclusion}

\label{sec:conclusion}
In this work, we present \model, a hybrid attention framework centered on computation allocation for multimodal understanding and generation. HLWA combines global visual linear attention with causal attention over the full text prefix within converted VLM layers, while operator error and task sensitivity guide full-attention retention for cross-modal interaction. With 75\% of VLM layers converted, \model-3B closely tracks its teacher on the reported image and video understanding benchmarks. At 64K tokens, \model-7B delivers $2.1\times$ prefill and $3.6\times$ decode speedups with a $3.4\times$ reduction in peak GPU memory over its full-attention teacher. A bidirectional variant further accelerates HunyuanVideo by $1.94\times$ with competitive generation quality. By coordinating global compression, exact token-level retrieval, and selective full attention, \model offers a foundation for more capable and scalable multimodal architectures.

\newpage
\section*{Acknowledgements}
This work was partially supported by the Zhongguancun Academy (Grant No.s C20250405), National Distinguished Young Scholars (62325603), National Natural Science Foundation of China (62236009, U22A20103, U2541222), CAS Project for Young Scientists in Basic Research (YSBR\-116), Beijing Science and 698 Technology Plan (Z241100004224011), and CAAI\-Tencent Rhino-Bird Open Research Fund.
\subsection*{AI use statement}
In this work, we used generative AI tools to assist with language polishing,
manuscript organization, and the presentation and checking of mathematical
arguments. The authors reviewed and independently verified all AI-assisted
text and derivations. Generative AI was not used to fabricate experimental
data or reported measurements. We take responsibility for the final content,
including all claims, proofs, results, and artifacts.

\subsection*{Ethics Statement}
This work studies efficient attention mechanisms for vision-language
understanding and video generation, and relies only on publicly available
benchmarks and datasets used in accordance with their licenses. It does not
involve human subjects, private data, or the release of new data. As with any
efficient generative or multimodal model, care should be taken to avoid misuse
(e.g., generation of misleading media); our contributions target computational
efficiency and do not introduce new capabilities beyond those of the underlying
teacher models.

\subsection*{Reproducibility Statement}
The VLM attention operator, layer-selection criterion, and four-stage
training procedure are described in \cref{sec:method}, with proofs of
the error statements provided in Appendix~\ref{app:theory}.
Training hyperparameters and evaluation benchmarks are summarized in
Appendix~\ref{app:training-details}.
Appendix~\ref{app:selector-controls} reports measured comparisons of
layer-selection strategies and sensitivity to $\lambda$ under a matched
full-attention budget, initialization, and direct-SFT protocol.
The bidirectional Video-DiT formulation and adaptation setup are
outlined in \S\ref{sec:dit-hlwa} and Appendix~\ref{app:dit-details},
respectively.

\bibliographystyle{iclr2027_conference}
\bibliography{iclr2027_conference}

\newpage
\appendix
\textbf{\large{Appendix}}
\section{Related Work}
\label{sec:related}

\paragraph{Efficient attention for long-context multimodal models.}
Numerous efforts have tried to break the $\mathcal{O}(N^2)$ cost of softmax attention. One line of work replaces softmax with a recurrent state at $\mathcal{O}(N)$ cost: linear attention~\citep{Katharopoulos} and gated variants such as GLA~\citep{gla}, Mamba-2~\citep{mamba2}, HGRN~\citep{HGRN} and Gated DeltaNet~\citep{yanggated} are now standard backbones for efficient sequence modelling, yet they consistently lose token-level retrieval relative to softmax~\citep{de2024griffin,ren2024samba}. Spiking linear attention also uses sparse additions to reduce computation in neuromorphic language models~\citep{xu2026nsllm}. A second line keeps softmax but reduces the input it sees, through token pruning and merging~\citep{Shen2024LongVUSA,Zhang2025LLaVAMiniEI,shu2025videoxl1}, KV-cache compression and quantisation~\citep{Tu2024VLCacheSA,Wang2024QVLMPQ,Xue2025VLMQEP}, or sparse-attention selectors~\citep{jiang2024minference,xu2025xattention,vecattention2026,xi2025sparsevideogenacceleratingvideo,qualcomm2025attentionsurgery,tsinghua2025timeviper}. FocusVTC~\citep{zhong2026focusvtc} compresses rendered documents with low-resolution global views and selectively increases resolution around relevant evidence. A third line combines the two into hybrid linear-softmax architectures, mixing the operators either across layers (a 3:1 linear-to-softmax ratio is now standard~\citep{lieber2024jamba,glorioso2024zamba2,minimax2025minimax01,moonshot2025kimilinear,li2025matvlm,ren2025vamba,wang2024longllava}) or within a single layer~\citep{ren2024samba,de2024griffin,dong2024hymba,falcon2025falconh1,zhanglolcats,lan2025liger}. InfiniteVL~\citep{tao2025infinitevl}, for example, interleaves Gated DeltaNet and sliding-window attention layers, applying the same token-mixing operator to visual and text tokens within each layer. Intra-layer hybrids typically combine both pathways over the full token sequence. In \model, each converted layer routes visual queries to Gated DeltaNet and text queries to causal softmax attention over the full text prefix. \model further selects the retained FA layers jointly by calibrated operator error and downstream task sensitivity, providing direct cross-modal interaction at those layers.

\paragraph{Vision-Language Models and video Diffusion Transformers.}
Two multimodal paradigms motivate this work, and both are bottlenecked by full softmax attention. \emph{Vision-Language Models} concatenate visual embeddings from a pre-trained vision encoder with text embeddings and process the joint sequence through a decoder-only LLM backbone, a recipe established by LLaVA~\citep{llava} and scaled by InternVL~\citep{Wang2025InternVL35AO,Zhu2025InternVL3EA}, Qwen-VL~\citep{wang2024qwen2vl,qwen2.5vl}, DeepSeek-VL~\citep{lu2024deepseekvl} and MiniCPM-V~\citep{yao2024minicpmv}; native dynamic-resolution support and 2D Multimodal RoPE in Qwen2.5-VL~\citep{qwen2.5vl} are essential for fine-grained document and chart parsing, and we inherit both. SVL~\citep{qiu2026svl} extends efficient vision-language learning to 3D perception by pairing spike-driven point attention with alignment across 3D, image, and text representations. HYDRA~\citep{qiu2026hydra} learns a shared image tokenizer for understanding and generation, and HYDRA-X~\citep{zhang2026hydrax} extends this approach to video with hierarchical temporal compression.

\emph{Video Diffusion Transformers (DiTs)}~\citep{peebles2023dit} model video generation as iterative denoising over a 3D latent grid of patch tokens, using bidirectional self-attention over the entire spatial-temporal sequence at every denoising step. Systems such as CogVideoX~\citep{yang2024cogvideox}, HunyuanVideo~\citep{kong2024hunyuanvideo} and Wan2.1~\citep{wan2025wan21} therefore incur quadratic attention repeatedly during sampling. SANA-Video~\citep{chen2025sana} demonstrates that bidirectional ReLU Linear Attention with 3D RoPE can scale global video mixing efficiently, but a pure linear operator can still lose fine-grained local interactions. This motivates our complementary local branch and the shared principle of combining global compression with exact retrieval. Long-horizon visual generation also relies on recovering relevant visual history. \citet{peng2026interleaved} retrieve scene-relevant states during interleaved image-text generation, and \citet{hu2026learningtoretrieve} learn to retrieve relevant history from a video world model's internal state.

\paragraph{Knowledge distillation for linearisation.}
Transferring a full-attention teacher into an efficient student is the standard recipe for hybrid models. LoLCATs~\citep{zhanglolcats} aligns student and teacher outputs with MSE on top of LoRA adapters; SUPRA~\citep{mercat2024linearizinglargelanguagemodels} performs full-parameter linearisation; MiniLM~\citep{wang2020minilm} distils the structural information encoded in attention maps. SpikingBrain~\citep{pan2026spikingbrain} adapts pretrained language models to linear and hybrid-linear architectures through staged conversion. \model adapts distillation to modality-aware attention replacement with a four-stage pipeline that combines layer-wise output alignment, importance-based attention layer selection, logit-level distillation, and text-supervised fine-tuning, enabling robust transfer in the multimodal setting.

\section{Preliminaries}
\label{sec:preliminaries}

\paragraph{Architecture Overview.}
In Vision-Language Models (VLMs), the input is a multimodal sequence $\mathbf X^{(0)}\in\mathbb R^{N\times d}$ whose row indices are partitioned into visual tokens $\mathcal V$ and text-side tokens $\mathcal T$, with $N=N_v+N_t$. The common contiguous layout $\mathbf X^{(0)}=[\mathbf E_{\mathrm{vision}};\mathbf E_{\mathrm{text}}]$ is a special case; the formulation also permits interleaved layouts.
Both full-attention and hybrid VLMs consist of a stack of $L$ layers. The forward pass of the $l$-th layer can be formalized as:
\begin{equation}
    \begin{aligned}
        \mathbf{H}^{(l)} &= \text{Mixer}^{(l)} \left(\mathbf{X}^{(l-1)} \right) + \mathbf{X}^{(l-1)},\\
        \mathbf{X}^{(l)} &= \text{FFN}^{(l)} \left( \mathbf{H}^{(l)} \right) + \mathbf{H}^{(l)},
    \end{aligned}
\end{equation}
where $\mathbf{X}^{(l)} \in \mathbb{R}^{N \times d}$ denotes the output embeddings of the $l$-th layer, and $\text{FFN}$ is the feed-forward network.
In a hybrid VLM architecture, the set of retained full-attention layers is specified by $\mathcal I_{\mathrm{FA}} \subset \{1, \ldots, L\}$. The sequence mixers are defined according to the layer index:
\begin{equation}
    \begin{aligned}
        \text{Mixer}^{(l)} = \begin{cases}
            \text{Softmax-Attn}^{(l)} & \text{if } l \in \mathcal I_{\mathrm{FA}}, \\
            \text{HLWA}^{(l)} & \text{otherwise}.
        \end{cases}
    \end{aligned}
\end{equation}
Throughout our formal derivations (and the schematic 8-layer stack in Fig.~\ref{fig:hero}c), layers use $1$-based indices $l \in \{1, \ldots, L\}$ mapping $\mathbf{X}^{(l-1)}$ to $\mathbf{X}^{(l)}$ from $\mathbf{X}^{(0)}$. Implementation configurations and diagnostic plots (Fig.~\ref{fig:hero}a,d, Fig.~\ref{fig:layer-selection}a, and Appendix~\ref{app:training-details}) report $0$-based block indices $i \in \{0, \ldots, L-1\}$, where block $i$ corresponds to formal layer $l = i + 1$.

\paragraph{Standard Attention in VLMs.}
In standard Transformer-based VLMs, the mixer layer uses softmax attention to capture cross-modal interactions. For a single attention head, it can be written as:
\begin{equation}
    \begin{aligned}
        \mathbf{Q} &= \mathbf{X} \mathbf{W}_q, \quad \mathbf{K} = \mathbf{X} \mathbf{W}_k, \quad \mathbf{V} = \mathbf{X} \mathbf{W}_v,\\
        \mathbf{O} &= \operatorname{Softmax}\!\left( \frac{\mathbf{Q}\mathbf{K}^\top}{\sqrt{d_k}} \right) \mathbf{V} \mathbf{W}_o,
    \end{aligned}
\end{equation}
where $\mathbf{W}_q, \mathbf{W}_k \in \mathbb{R}^{d \times d_k}$, $\mathbf{W}_v \in \mathbb{R}^{d \times d_v}$, and $\mathbf{W}_o \in \mathbb{R}^{d_v \times d}$ are learnable single-head projection matrices (concatenating $H$ heads uses $\mathbf{W}_o \in \mathbb{R}^{H d_v \times d}$ as in Eq.~\eqref{eq:hlwa-reassembly}). While highly expressive, the $\mathcal{O}(N^2)$ computational complexity of softmax attention becomes a prohibitive bottleneck when scaling to high-resolution images or long-context videos.

\paragraph{Linear Attention and Recurrent Formulation.}
Linear attention simplifies the traditional attention mechanism by replacing the exponential similarity $\exp(\mathbf{q}_t^\top \mathbf{k}_i / \sqrt{d_k})$ between column vectors $\mathbf{q}_t, \mathbf{k}_i \in \mathbb{R}^{d_k}$ with a kernel function $k(\mathbf{q}_t, \mathbf{k}_i)$~\citep{Katharopoulos, HGRN}, typically induced by a feature map $\phi$ via $k(\mathbf{x}, \mathbf{y}) = \langle \phi(\mathbf{x}), \phi(\mathbf{y}) \rangle$.

To avoid quadratic pairwise evaluation, causal Linear Attention and RNN variants express causal mixing as a fixed-state recurrence. Writing $\mathbf{x}_t = (\mathbf{X}_{t,:})^\top \in \mathbb{R}^d$ for the column vector transposing row $t$ of $\mathbf{X}$, an illustrative scalar-gated additive matrix recurrence at step $t$ takes the form:
\begin{align}
    \mathbf{q}_t &= \phi(\mathbf{W}_q^\top \mathbf{x}_t) \in \mathbb{R}^{d_k}, \quad \mathbf{k}_t = \phi(\mathbf{W}_k^\top \mathbf{x}_t) \in \mathbb{R}^{d_k}, \quad \mathbf{v}_t = \mathbf{W}_v^\top \mathbf{x}_t \in \mathbb{R}^{d_v}, \label{eq:token-proj} \\
    \mathbf{S}_t &= \alpha_t \mathbf{S}_{t-1} + \beta_t \mathbf{v}_t \mathbf{k}_t^\top \in \mathbb{R}^{d_v \times d_k}, \label{eq:update-rule} \\
    \mathbf{o}_t &= \mathbf{S}_t \mathbf{q}_t \in \mathbb{R}^{d_v}, \label{eq:query-rule}
\end{align}
where $\mathbf{q}_t^\top, \mathbf{k}_t^\top, \mathbf{v}_t^\top$ are the $t$-th rows of $\phi(\mathbf{X}\mathbf{W}_q), \phi(\mathbf{X}\mathbf{W}_k), \mathbf{X}\mathbf{W}_v$, and $\mathbf{S}_t$ is a matrix-valued \textit{recurrent state}. Eqs.~\eqref{eq:update-rule} and~\eqref{eq:query-rule} exemplify an additive outer-product \textit{update rule} and linear \textit{query rule}.

Specific modern architectures generalize or depart from Eqs.~\eqref{eq:update-rule}--\eqref{eq:query-rule} in state shape, decay structure, and write transitions, as listed in Appendix Table~\ref{tab:rule}: HGRN maintains a vector state $\mathbf{S}_t \in \mathbb{R}^{d_v}$ with element-wise readout $\mathbf{S}_t \odot \mathbf{q}_t$, GLA replaces scalar $\alpha_t$ with channel-wise matrix decay, and Gated DeltaNet erases the previous state along $\mathbf{k}_t$ via $\mathbf{S}_{t-1}(\mathbf{I} - \beta_t \mathbf{k}_t \mathbf{k}_t^\top)$ prior to writing. Matrix-state variants incur $\mathcal{O}(N d_k d_v)$ time complexity (and $\mathcal{O}(N d_v)$ for vector-state HGRN), enabling efficient processing of long multimodal sequences. We compare all four mixers under the same HLWA routing and training pipeline.

\section{Additional HLWA Details and Proofs}
\label{app:theory}

We follow the convention of \S\ref{sec:heterogeneity}: all row-level symbols below are evaluated at a fixed layer and head, whose indices are suppressed.

\subsection{Visual Linear-Attention State Updates}

Table~\ref{tab:rule} summarizes the recurrent state updates and readout rules for the four linear-attention variants considered in this work. All models maintain a fixed-size hidden state $\mathbf S_{\mathtt{t}}$ that is updated at each visual token and read out via a query projection. HGRN~\citep{HGRN} uses a scalar gate $\alpha_{\mathtt{t}}$ with an element-wise EMA over values, yielding a vector-valued state $\mathbf S_{\mathtt{t}}\in\mathbb R^{d_{\mathtt{v}}}$ that is read out by an element-wise query modulation. GLA~\citep{gla} and Mamba-2~\citep{mamba2} generalize to matrix-valued states $\mathbf S_{\mathtt{t}}\in\mathbb R^{d_{\mathtt{v}}\times d_{\mathtt{k}}}$ by accumulating outer products $\mathbf v_{\mathtt{t}}\mathbf k_{\mathtt{t}}^\top$, differing in whether the decay is element-wise (GLA) or scalar (Mamba-2). Gated DeltaNet~\citep{yanggated} further introduces a delta rule that erases the old key direction before writing, with transition matrix $\mathbf G_{\mathtt{t}}=\alpha_{\mathtt{t}}(\mathbf I-\beta_{\mathtt{t}}\mathbf k_{\mathtt{t}}\mathbf k_{\mathtt{t}}^\top)$ so that $\mathbf S_{\mathtt{t}}=\mathbf S_{\mathtt{t}-1}\mathbf G_{\mathtt{t}}+\beta_{\mathtt{t}}\mathbf v_{\mathtt{t}}\mathbf k_{\mathtt{t}}^\top$ (Fig.~\ref{fig:hero}b), improving in-context associative recall. We adopt Gated DeltaNet as the default visual LA operator in \model due to its favorable trade-off between state expressiveness and convergence speed observed during Stage-1 distillation.

\begin{table}[h]
\centering
\caption{Representative state updates and readouts for visual
linear-attention variants. HGRN uses matching query and state dimensions
($d_{\mathtt{k}}=d_{\mathtt{v}}$) for its element-wise readout.}
\label{tab:rule}
\setlength{\tabcolsep}{3pt}
\renewcommand{\arraystretch}{1.18}
\small
\begin{adjustbox}{max width=0.96\columnwidth}
\begin{tabular}{@{}lll@{}}
\toprule
\textbf{Model} & \textbf{Representative state update} & \textbf{Readout rule} \\
\midrule
HGRN~\citep{HGRN}
& $\begin{aligned}
    \mathbf S_{\mathtt{t}}
    &=\alpha_{\mathtt{t}}\mathbf S_{\mathtt{t}-1}
      +(1-\alpha_{\mathtt{t}})\mathbf v_{\mathtt{t}}
      \in\mathbb R^{d_{\mathtt{v}}}
\end{aligned}$
& $\mathbf o_{\mathtt{t}}=\mathbf S_{\mathtt{t}}\odot\mathbf q_{\mathtt{t}}\in\mathbb R^{d_{\mathtt{v}}}$ \\
GLA~\citep{gla}
& $\begin{aligned}
    \mathbf S_{\mathtt{t}}
    &=\mathbf S_{\mathtt{t}-1}\odot
      (\mathbf 1\alpha_{\mathtt{t}}^\top)
      +\mathbf v_{\mathtt{t}}\mathbf k_{\mathtt{t}}^\top
      \in\mathbb R^{d_{\mathtt{v}}\times d_{\mathtt{k}}}
\end{aligned}$
& $\mathbf o_{\mathtt{t}}=\mathbf S_{\mathtt{t}}\mathbf q_{\mathtt{t}}
   \in\mathbb R^{d_{\mathtt{v}}}$ \\
Mamba-2~\citep{mamba2}
& $\begin{aligned}
    \mathbf S_{\mathtt{t}}
    &=\alpha_{\mathtt{t}}\mathbf S_{\mathtt{t}-1}
      +\mathbf v_{\mathtt{t}}\mathbf k_{\mathtt{t}}^\top
      \in\mathbb R^{d_{\mathtt{v}}\times d_{\mathtt{k}}}
\end{aligned}$
& $\mathbf o_{\mathtt{t}}=\mathbf S_{\mathtt{t}}\mathbf q_{\mathtt{t}}
   \in\mathbb R^{d_{\mathtt{v}}}$ \\
\textbf{Gated DeltaNet}~\citep{yanggated}
& $\begin{aligned}
    \mathbf S_{\mathtt{t}}
    &=
    \alpha_{\mathtt{t}}\mathbf S_{\mathtt{t}-1}
    (\mathbf I-\beta_{\mathtt{t}}\mathbf k_{\mathtt{t}}\mathbf k_{\mathtt{t}}^\top) \\
    &\quad
    +\beta_{\mathtt{t}}\mathbf v_{\mathtt{t}}\mathbf k_{\mathtt{t}}^\top
    \in\mathbb R^{d_{\mathtt{v}}\times d_{\mathtt{k}}}
\end{aligned}$
& $\mathbf o_{\mathtt{t}}=\mathbf S_{\mathtt{t}}\mathbf q_{\mathtt{t}}
   \in\mathbb R^{d_{\mathtt{v}}}$ \\
\bottomrule
\end{tabular}
\end{adjustbox}
\end{table}

\subsection{Visual Compression Certificates}

\paragraph{Centered LogSumExp and Softmax expansion.}
Let $\delta_j=z_j-\bar z$,
$\rho=\|\boldsymbol\delta\|_\infty$, and
$\mu_m=n_i^{-1}\sum_j\delta_j^m$. Since $\mu_1=0$, expanding the
exponential and then $\log(1+x)$ gives
\begin{equation}
\begin{split}
    J(\mathbf z)
    &=
    \log\!\left(\frac{1}{n_i}\sum_j e^{\delta_j}\right) \\
    &=
    \log\!\left(
    1+\frac{\mu_2}{2}+\frac{\mu_3}{6}
    +\mathcal O(\rho^4)
    \right) \\
    &=
    \frac{\mu_2}{2}
    +\frac{\mu_3}{6}
    +\mathcal O(\rho^4)
    =
    \frac{1}{2}\operatorname{Var}_{\mathbf u}(\mathbf z)
    +\mathcal O(\rho^3),
\end{split}
\end{equation}
which proves Eq.~\eqref{eq:lse-taylor}. Using
$\operatorname{Softmax}=\nabla\operatorname{LSE}$, or directly expanding
$e^{\delta_j}/\sum_r e^{\delta_r}$, also gives
\begin{equation}
    p_{ij}
    =
    \frac{1}{n_i}
    \left[
    1+\delta_j
    +\frac{1}{2}\left(\delta_j^2-\mu_2\right)
    \right]
    +\mathcal O\!\left(\frac{\rho^3}{n_i}\right).
    \label{eq:appendix-softmax-expansion}
\end{equation}
Each displayed truncation sums to one, although a finite truncation need not
remain componentwise nonnegative.

For the row-wise state form, let
$n_i=|\mathcal A_i|$,
$\bar z_i=n_i^{-1}\sum_j z_{ij}$,
$\delta_{ij}=z_{ij}-\bar z_i$,
$\bar{\mathbf v}_i=n_i^{-1}\sum_j\mathbf v_j$, and
$\bar{\mathbf k}_i=n_i^{-1}\sum_j\mathbf k_j$. Define
\begin{equation}
    \mathbf C_i
    =
    \frac{1}{n_i\sqrt{d_k}}
    \sum_{j\in\mathcal A_i}
    (\mathbf v_j-\bar{\mathbf v}_i)
    (\mathbf k_j-\bar{\mathbf k}_i)^\top.
    \label{eq:centered-kv-state}
\end{equation}
Because
$\delta_{ij}=\mathbf q_i^\top(\mathbf k_j-\bar{\mathbf k}_i)/\sqrt{d_k}$
and $\sum_j\delta_{ij}=0$, the first-order output in
Proposition~\ref{prop:centered-softmax} has the fixed-size state form
\begin{equation}
    \mathbf o_i^{(1)}
    =
    \bar{\mathbf v}_i+\mathbf C_i\mathbf q_i.
    \label{eq:centered-linear-state}
\end{equation}

\begin{proof}[Proof of Proposition~\ref{prop:centered-softmax}]
For a non-asymptotic first-order remainder, define the path
\begin{equation}
    p_j(a)
    =
    \frac{e^{a\delta_j}}{\sum_r e^{a\delta_r}},
    \qquad
    m(a)=\sum_jp_j(a)\delta_j,
    \qquad
    \sigma^2(a)=\sum_jp_j(a)(\delta_j-m(a))^2.
\end{equation}
Direct differentiation yields
\begin{equation}
    p_j'(a)=p_j(a)(\delta_j-m(a)),
    \qquad
    p_j''(a)
    =
    p_j(a)\left[(\delta_j-m(a))^2-\sigma^2(a)\right].
\end{equation}
Because all $\delta_j\in[-\rho_i,\rho_i]$, Popoviciu's inequality gives
$\sigma^2(a)\leq\rho_i^2$, and therefore
\begin{equation}
    \|\mathbf p''(a)\|_1
    \leq
    \sum_jp_j(a)
    \left[(\delta_j-m(a))^2+\sigma^2(a)\right]
    =
    2\sigma^2(a)
    \leq
    2\rho_i^2.
\end{equation}
The integral form of Taylor's theorem now gives
\begin{equation}
    p_{ij}
    =
    \frac{1+\delta_{ij}}{n_i}+r_{ij},
    \qquad
    \mathbf r_i
    =
    \int_0^1(1-a)\mathbf p''(a)\,da,
    \qquad
    \|\mathbf r_i\|_1\leq\rho_i^2.
\end{equation}
Both $\mathbf p_i$ and its first-order truncation sum to one, so
$\sum_jr_{ij}=0$. Moreover,
\begin{equation}
    \mathbf C_i\mathbf q_i
    =
    \frac{1}{n_i}
    \sum_j\delta_{ij}(\mathbf v_j-\bar{\mathbf v}_i)
    =
    \frac{1}{n_i}\sum_j\delta_{ij}\mathbf v_j.
\end{equation}
Consequently,
\begin{equation}
    \mathbf o_i^{\mathrm{FA}}
    -
    \bar{\mathbf v}_i
    -
    \mathbf C_i\mathbf q_i
    =
    \sum_jr_{ij}\mathbf v_j.
\end{equation}
The positive and negative parts of $\mathbf r_i$ have the same mass
$\gamma=\|\mathbf r_i\|_1/2$. After normalization, they define two convex
combinations of the value vectors, whose distance is at most $D_i$.
Hence
\begin{equation}
    \left\|\sum_jr_{ij}\mathbf v_j\right\|_2
    \leq
    \frac{D_i}{2}\|\mathbf r_i\|_1
    \leq
    \frac{D_i}{2}\rho_i^2,
\end{equation}
which proves Eq.~\eqref{eq:centered-softmax-output}.
\end{proof}

For completeness, if
$\psi(a)=\log(n_i^{-1}\sum_j e^{a\delta_j})$, then the entropy deficit
satisfies $\Delta=\psi'(1)-\psi(1)$ and therefore
\begin{equation}
    \Delta
    =
    \frac{1}{2}\operatorname{Var}_{\mathbf u}(\mathbf z)
    +
    \mathcal O(\rho^3).
\end{equation}
These expansions are used only as calibration diagnostics; exact LogSumExp and
entropy statistics are used in all reported measurements.

\paragraph{Entropy-deficit certificate.}
\begin{proof}[Proof of Proposition~\ref{prop:entropy-deficit}]
Let $\mathbf u_i$ be uniform on $\mathcal A_i$. The entropy deficit is exactly
\begin{equation}
    D_{\mathrm{KL}}(\mathbf p_i\Vert\mathbf u_i)
    =
    \sum_jp_{ij}\log(n_ip_{ij})
    =
    \log n_i-H(\mathbf p_i)
    =
    \Delta_i.
\end{equation}
For $a_j=p_{ij}-1/n_i$, we have $\sum_ja_j=0$. Let
$\gamma=\sum_{j:a_j>0}a_j=\frac{1}{2}\sum_j|a_j|
=\operatorname{TV}(\mathbf p_i,\mathbf u_i)$. When $\gamma>0$, the normalized
positive and negative parts of $\{a_j\}$ define two convex combinations
$\mathbf v^+$ and $\mathbf v^-$ of the value vectors, and hence
\begin{equation}
    \left\|
    \mathbf o^{\mathrm{FA}}_i
    -
    \bar{\mathbf v}_i
    \right\|_2
    =
    \gamma\|\mathbf v^+-\mathbf v^-\|_2
    \leq
    D_i\operatorname{TV}(\mathbf p_i,\mathbf u_i).
\end{equation}
Pinsker's inequality gives
$\operatorname{TV}(\mathbf p_i,\mathbf u_i)
\leq\sqrt{D_{\mathrm{KL}}(\mathbf p_i\Vert\mathbf u_i)/2}$.
Combining this with $\operatorname{TV}(\mathbf p_i,\mathbf u_i)\leq1$
gives the minimum in Eq.~\eqref{eq:entropy-bound}.
The case $\gamma=0$ is immediate.
\end{proof}

\subsection{Visual Conditioning and Replacement Error}
\label{app:visual-routing-bridge}

Fix a layer, head, teacher hidden state, and attention mask. For a visual
query $i\in\mathcal V$, partition its legal keys as
\begin{equation}
    \mathcal A_i^V=\mathcal A_i\cap\mathcal V,\qquad
    \mathcal A_i^T=\mathcal A_i\cap\mathcal T,\qquad
    \tau_i^{v\to t}=\sum_{j\in\mathcal A_i^T}p_{ij}.
\end{equation}
Assume finite logits and $\mathcal A_i^V\ne\varnothing$, so
$0\leq\tau_i^{v\to t}<1$. Conditioning the teacher distribution gives
\begin{equation}
    p_{ij}^V=\frac{p_{ij}}{1-\tau_i^{v\to t}}
    =\frac{e^{z_{ij}}}{\sum_{r\in\mathcal A_i^V}e^{z_{ir}}},
    \qquad
    \boldsymbol\mu_i^V=\sum_{j\in\mathcal A_i^V}p_{ij}^V\mathbf v_j.
    \label{eq:visual-conditional-attention}
\end{equation}
For $\tau_i^{v\to t}>0$, define
$p_{ij}^T=p_{ij}/\tau_i^{v\to t}$ on $\mathcal A_i^T$ and
$\boldsymbol\mu_i^T=\sum_{j\in\mathcal A_i^T}p_{ij}^T\mathbf v_j$.
When $\tau_i^{v\to t}=0$, every omission term multiplied by this mass
is defined as zero, without requiring a mean over an empty text set.
A self-inclusive causal mask ensures that $\mathcal A_i^V$ is nonempty
for a visual query. The conditional statements below do not apply to a
mask with $\mathcal A_i^V=\varnothing$.

\paragraph{Omission and compression.}
Partitioning the teacher output yields
$\mathbf o_i^{\mathrm{FA}}=(1-\tau_i^{v\to t})\boldsymbol\mu_i^V
+\tau_i^{v\to t}\boldsymbol\mu_i^T$. Adding and subtracting
$\boldsymbol\mu_i^V$ therefore gives the exact identity
\begin{equation}
    \mathbf o_i^{\mathrm{FA}}-\mathbf o_i^{\mathrm{LA}}
    =\underbrace{\tau_i^{v\to t}
      (\boldsymbol\mu_i^T-\boldsymbol\mu_i^V)}_{\mathbf a_i}
    +\underbrace{(\boldsymbol\mu_i^V-\mathbf o_i^{\mathrm{LA}})}_{\mathbf b_i},
    \label{eq:visual-error-decomposition}
\end{equation}
where $\mathbf o_i^{\mathrm{LA}}$ is the actual visual-only mixer output
on the same teacher input. The two vectors represent omitted direct text
access and approximation of the conditional visual output, respectively.
Writing $\eta_i^V=\|\mathbf b_i\|_2$, the triangle inequality proves
Eq.~\eqref{eq:visual-routing-bound} and gives
\begin{equation}
    \epsilon_i^{\mathrm{LA}}
    \leq\tau_i^{v\to t}\|\boldsymbol\mu_i^T-\boldsymbol\mu_i^V\|_2
       +\eta_i^V
    \leq\tau_i^{v\to t}D_i+\eta_i^V,
\end{equation}
where $D_i$ is the diameter over all legal values. Both conditional means
are convex combinations of those values when their masses are positive.
The squared error retains a cross term:
\begin{equation}
    (\epsilon_i^{\mathrm{LA}})^2
    =\|\mathbf a_i\|_2^2+\|\mathbf b_i\|_2^2
      +2\langle\mathbf a_i,\mathbf b_i\rangle.
    \label{eq:visual-error-cross-term}
\end{equation}
No orthogonality is assumed, so the two squared contributions cannot
in general be added independently.

\paragraph{Compression diagnostics on visual keys.}
To apply Propositions~\ref{prop:centered-softmax} and
\ref{prop:entropy-deficit} to $\boldsymbol\mu_i^V$, recompute the
statistics inside $\mathcal A_i^V$:
\begin{align}
    n_i^V&=|\mathcal A_i^V|,\qquad
    \bar z_i^V=\frac{1}{n_i^V}\sum_{j\in\mathcal A_i^V}z_{ij},
    \qquad \delta_{ij}^V=z_{ij}-\bar z_i^V,\\
    \rho_i^V&=\max_{j\in\mathcal A_i^V}|\delta_{ij}^V|,\qquad
    \Delta_i^V=\log n_i^V-H(\mathbf p_i^V),\\
    D_i^V&=\operatorname{diam}\{\mathbf v_j:j\in\mathcal A_i^V\}.
\end{align}
Let $\bar{\mathbf v}_i^V=(n_i^V)^{-1}
\sum_{j\in\mathcal A_i^V}\mathbf v_j$ and
$\mathbf o_i^{(1,V)}=(n_i^V)^{-1}
\sum_{j\in\mathcal A_i^V}(1+\delta_{ij}^V)\mathbf v_j$.
Since $\mathbf p_i^V$ is precisely softmax on the restricted logits,
the same proofs give
\begin{align}
    \|\boldsymbol\mu_i^V-\mathbf o_i^{(1,V)}\|_2
    &\leq\frac{D_i^V}{2}(\rho_i^V)^2,\\
    \|\boldsymbol\mu_i^V-\bar{\mathbf v}_i^V\|_2
    &\leq D_i^V\min\!\left\{1,\sqrt{\frac{\Delta_i^V}{2}}\right\}.
    \label{eq:visual-conditional-certificates}
\end{align}
These certificates concern the specified linear surrogate and uniform
value aggregation. They do not directly bound $\eta_i^V$ for a learned
Gated DeltaNet, and the all-key statistics $\rho_i$ and $\Delta_i$ cannot
simply replace the conditional statistics above. Nor does high entropy
control the omission term: with one visual value $0$, one text value $1$,
and equal logits, $\rho_i=\Delta_i=0$ but
$\mathbf o_i^{\mathrm{FA}}=1/2$ and $\boldsymbol\mu_i^V=0$.

\paragraph{Relation to layer calibration.}
Because $\epsilon_i^{\mathrm{LA}}$ in Eq.~\eqref{eq:visual-la-error} is the
Euclidean norm of the full decomposition in
Eq.~\eqref{eq:visual-error-decomposition}, the visual contributions to
$\mathcal E_l$ and $\mathcal U_l$ jointly reflect omitted cross-modal access
and conditional visual compression (including their cross term in
Eq.~\eqref{eq:visual-error-cross-term}). All bounds here are single-layer
statements evaluated at fixed teacher inputs, without assuming that all-key
attention is preserved inside the visual mixer or bounding error propagation
under simultaneous multi-layer conversion.

\subsection{HLWA Layer-Error Decomposition}

\begin{proof}[Proof of Proposition~\ref{prop:hlwa-error}]
For a text query, $\mathcal P_i^t=\mathcal A_i\cap\mathcal T$ contains all legal text keys, and $\mathcal R_i=\mathcal A_i\cap\mathcal V$ contains the omitted visual keys. The retained full-attention mass is $1-\tau_i$, where $\tau_i$ is the attention mass on those visual keys. Since the text branch uses the same logits and only renormalizes over $\mathcal P_i^t$,
\begin{equation}
    \mathbf o^{\mathrm{text}}_i
    =
    \frac{1}{1-\tau_i}
    \sum_{j\in\mathcal P_i^t}p_{ij}\mathbf v_j
    =
    \boldsymbol\mu^P_i.
\end{equation}
Partitioning full attention over $\mathcal P_i^t$ and $\mathcal R_i$ gives
\begin{equation}
    \mathbf o^{\mathrm{FA}}_i
    =
    (1-\tau_i)\boldsymbol\mu^P_i
    +
    \tau_i\boldsymbol\mu^R_i,
\end{equation}
and therefore
\begin{equation}
    \left\|
    \mathbf o^{\mathrm{FA}}_i-\mathbf o^{\mathrm{text}}_i
    \right\|_2^2
    =
    \tau_i^2
    \left\|
    \boldsymbol\mu^R_i-\boldsymbol\mu^P_i
    \right\|_2^2.
\end{equation}
Both means lie in the convex hull of
$\{\mathbf v_j:j\in\mathcal A_i\}$, so
$\|\boldsymbol\mu^R_i-\boldsymbol\mu^P_i\|_2\leq D_i$.
The $\tau_i=0$ case is defined as zero; for finite logits and a nonempty text-prefix key set, $\tau_i<1$.

For visual queries, $\epsilon_i^{\mathrm{LA}}$ is the norm of the full
error vector in Eq.~\eqref{eq:visual-error-decomposition}, including both
omission and compression. Reassembly only permutes query rows, and
concatenating heads preserves the Frobenius norm. Summing the squared
text-row errors and $(\epsilon_i^{\mathrm{LA}})^2$ over disjoint rows and
all heads gives the equality in Eq.~\eqref{eq:hlwa-error}; the text-row
diameter bound gives its final inequality.

Finally, submultiplicativity bounds the post-projection Frobenius error by
$\|\mathbf O_l^{\mathrm{HLWA}}-\mathbf O_l^{\mathrm{FA}}\|_F\|\mathbf W_o\|_2$;
squaring gives the projection statement.
\end{proof}

\section{Training Details and Evaluation Benchmarks}
\label{app:training-details}
\label{app:eval-benchmarks}

\subsection{Training Hyperparameters}

Table~\ref{tab:train-hyper} summarizes the per-stage configuration. Optimization stages (Stages~1, 3, and~4) use AdamW~\citep{loshchilov2019adamw} with $\beta=(0.9, 0.999)$, gradient clipping at 5.0, and a Warmup-Stable-Decay scheduler (10\% warmup, 10\% decay), whereas Stage~2 performs forward-only calibration and validation scoring for layer selection without parameter updates.

\begin{table}[h]
\centering
\caption{\textbf{Per-stage training hyperparameters.}
N/A denotes no optimizer training in Stage~2.}
\label{tab:train-hyper}
\setlength{\tabcolsep}{5pt}
\renewcommand{\arraystretch}{1.15}
\small
\begin{tabular}{@{}lcccc@{}}
\toprule
& \textbf{Stage 1} & \textbf{Stage 2} & \textbf{Stage 3} & \textbf{Stage 4} \\
& MSE distill. & Layer select. & KD & SFT \\
\midrule
Batch size        & 128 & N/A & 64 & 64 \\
Steps             & 20K & N/A & 20K & 10K \\
Learning rate     & $1{\times}10^{-3}$ & N/A & $5{\times}10^{-4}$ & $5{\times}10^{-5}$ \\
Weight decay      & 0.05 & N/A & 0.05 & 0.0 \\
Max seq.\ length  & 4096 & 4096 & 8192 & 32768 \\
\bottomrule
\end{tabular}
\end{table}

\paragraph{Stage 2 (Layer selection).}
On a held-out calibration split disjoint from all reported test sets, we measure the normalized Stage-1 operator risk and the validation drop caused by each single-layer replacement. Their percentile ranks are combined via Eq.~\eqref{eq:layer-importance} to retain the highest-scoring 25\% of layers as full attention.

\paragraph{Attention configuration.}
The text branch applies softmax attention to all causally available text
keys, with $\mathcal P_i^t=\mathcal A_i\cap\mathcal T$ and
$n_i^t=|\mathcal P_i^t|$. The reported HLWA models use this rule throughout VLM calibration,
training, and evaluation, without a fixed text-window cap or window-size
search. The text KV cache therefore grows with the text-prefix length;
the per-stage maximum sequence lengths in Table~\ref{tab:train-hyper}
are stage-specific input-length limits, not attention-window sizes. Following Stage~2, we replace 75\% of the layers with HLWA and retain
the remaining 25\% as full-attention layers. Using $0$-based block indices
$i\in\{0,\ldots,L-1\}$ (corresponding to formal layer $l=i+1$), we set
$\lambda=0.6$ and $k=9$ for the 36-layer 3B model, retaining full attention
at $i\in\{0,2,3,7,14,15,17,20,29\}$; for the 28-layer 7B model, we likewise
set $\lambda=0.6$ and $k=7$, retaining full attention at
$i\in\{0,2,5,11,13,15,22\}$.

\subsection{Video-DiT Operator and Evaluation Details}
\label{app:dit-details}

\paragraph{Operator configuration.}
The Video-DiT extension uses HunyuanVideo-13B and combines bidirectional
ReLU linear attention with local exact attention over visual latent tokens
(\S\ref{sec:dit-hlwa}). The global branch aggregates all visual tokens using
3D rotary features, while the local branch preserves fine-grained neighborhood
interactions across latent patches.

\paragraph{Normalization of the global branch.}
Let $\mathbf a_i=\operatorname{ReLU}(\mathbf q_i)$,
$\mathbf b_j=\operatorname{ReLU}(\mathbf k_j)$, and
$\mathbf R_i=\mathbf R_{\mathrm{3D}}(\mathbf c_i)$. Expanding
Eq.~\eqref{eq:dit-linear} gives
\begin{equation}
    \mathbf o_i^{\mathrm{bi\text{-}LA}}=\sum_j w_{ij}\mathbf v_j,
    \qquad
    w_{ij}=\frac{\mathbf a_i^\top\mathbf R_i^\top\mathbf R_j\mathbf b_j}
    {\mathbf a_i^\top\sum_r\mathbf b_r+\varepsilon_{\mathrm{LA}}}.
    \label{eq:dit-effective-weights}
\end{equation}
The denominator uses unrotated, nonnegative features, while the numerator
preserves relative 3D positional interactions through the rotations.
For $\varepsilon_{\mathrm{LA}}>0$, the denominator is at least
$\varepsilon_{\mathrm{LA}}$. The numerator can nevertheless be signed,
and the weights need not sum to one. Consequently, this output is not
generally a convex combination of the values: a positive stabilizer
$\varepsilon_{\mathrm{LA}}$ prevents a zero algebraic denominator, but does
not by itself bound output amplification independently of feature magnitudes.

\paragraph{Training setup.}
Following the STA-style adaptation protocol~\citep{chen2025sta}, we
fine-tune HunyuanVideo-13B on 2{,}000 synthetic videos generated by its
frozen full-attention teacher using Mixkit prompts. Each video contains
117 frames at $1280\times768$ resolution, with VAE latents and text
embeddings precomputed. Training runs for 1{,}600 steps on eight NVIDIA
A800 GPUs with FSDP and context parallelism, using a global batch size
of 2, a constant learning rate of $2\times10^{-5}$, and seed 42.
We use AdamW with $\beta=(0.9,0.999)$, optimizer stabilizer
$\epsilon_{\mathrm{AdamW}}=10^{-8}$ (distinct from $\varepsilon_{\mathrm{LA}}$
in Eq.~\eqref{eq:dit-effective-weights}), weight decay 0.01 excluding biases
and normalization parameters, and gradient clipping at 1.0. All student DiT parameters are updated; the VAE, external text
encoders, and teacher remain frozen. Computation uses BF16, with linear
states, reductions, and losses accumulated in FP32.

\paragraph{Inference and VBench evaluation.}
The reported sampling setup uses 50 Euler steps, flow shift 7, embedded
guidance 6, and external classifier-free guidance (CFG)~\citep{kong2024hunyuanvideo}.
Evaluation generates
129 frames at $1280\times720$ and 24 fps, corresponding to 118{,}800
visual tokens, on NVIDIA H100 GPUs. We follow the official
16-dimension VBench protocol~\citep{huang2024vbench} and
\texttt{VBench\_full\_info.json}, generating five samples per prompt
and 25 for temporal-flickering evaluation with static-video filtering.
The reported comparisons share prompts, seeds, initial noise, and sampling
settings, without sample selection or prompt rewriting.

\subsection{Evaluation Benchmarks}

We evaluate on three groups of benchmarks:
\begin{itemize}[leftmargin=*,nosep]
    \item \textbf{Image understanding} (11 benchmarks): MMMU~\citep{yue2024mmmu}, MME~\citep{fu2023mme}, MMBench~\citep{liu2024mmbench}, MMStar~\citep{chen2024mmstar}, AI2D~\citep{kembhavi2016ai2d}, ChartQA~\citep{masry2022chartqa}, TextVQA~\citep{singh2019textvqa}, DocVQA~\citep{mathew2021docvqa}, InfoVQA~\citep{mathew2022infographicvqa}, OCRBench~\citep{liu2024ocrbench}, RealWorldQA~\citep{xai2024realworldqa}.
    \item \textbf{Video understanding} (5 benchmarks): MVBench~\citep{li2024mvbench}, LongVideoBench~\citep{wu2024longvideobench}, MLVU~\citep{zhou2024mlvu}, VideoMME~\citep{fu2024videomme}, LVBench~\citep{wang2024lvbench}.
    \item \textbf{Video generation}: VBench~\citep{huang2024vbench} on HunyuanVideo-13B.
\end{itemize}

\section{Runtime Evaluation Details and Scope}
\label{app:runtime-details}

\paragraph{Profiling configuration.}
Figure~\ref{fig:speedup-comparison} reports measurements at 4K, 8K, 16K,
32K, and 64K tokens. Its end-to-end comparison uses \model-7B and
Qwen2.5-VL-7B; the default hybrid retains 25\% FA layers.
At 64K, the measured operator forward/backward ratios are
$31.2\times/21.6\times$, prefill/decode ratios are $2.1\times/3.6\times$,
and memory reductions are $3.4\times$ and $16.1\times$ for 25\% and
0\% retained FA, respectively. All operator, prefill, decode, and memory
results in the figure were measured using eight NVIDIA A800 GPUs.

\paragraph{Metric definitions.}
For matched workloads, latency speedup is defined as
$t_{\mathrm{FA}}/t_{\mathrm{hybrid}}$ and memory reduction as
$M_{\mathrm{FA}}/M_{\mathrm{hybrid}}$. Decode throughput is the number
of generated tokens included in the timed interval, summed across the
batch, divided by that interval.

\paragraph{Architectural scope of the memory comparison.}
HLWA maintains a fixed-size visual recurrent state but the complete
causal text KV prefix. At fixed dimensions, text-cache storage grows
as $\mathcal O(N_t)$ and text-attention prefill as $\mathcal O(N_t^2)$.
Retained FA layers additionally incur $\mathcal O(N)$ KV storage and
$\mathcal O(N^2)$ prefill for $N=N_v+N_t$. Gains therefore depend on
modality composition. The 0\% FA curve is a resource-profiling ablation rather than a
quality-validated deployment setting: under modality-separated HLWA and
token-wise remaining operations—assuming fixed text inputs, fixed
positional/layout coordinates, and initially unmixed text embeddings—removing
every FA layer eliminates the information path from visual-token contents to
text outputs, which neither shared projection weights nor residual connections
restore.

\section{Additional Controls and Validation Details}
\label{app:validation-details}
This section complements the training protocol in
Appendix~\ref{app:training-details} with layer-selection controls,
$\lambda$ sensitivity, and video-frame scaling.

\subsection{Layer-Selection Controls}
\label{app:selector-controls}

We compare five layer-selection strategies at 25\% retained FA.
Uniform retains evenly spaced layers, while Bound-only, Realized-only,
Benchmark-only, and Joint select the top-$k$ layers using
$\mathcal{R}_l^{\mathrm{th}}$, $r_l$, $d_l$, and $s_l$, respectively.
Bound-only uses a calibration-dependent upper bound containing measured
visual replacement error, and Joint uses $\lambda=0.6$.

All selectors share the Qwen2.5-VL-3B initialization, calibrated layer
candidates, full-prefix causal text attention, and direct-SFT schedule on the same
3M-example subset of LLaVA-OneVision-1.5-Instruct, retaining nine of 36 FA layers.
Under this protocol, Joint achieves 77.8 Avg.\ QA and 54.4 VideoMME
(Table~\ref{tab:hlwa_architecture_checks}).
Its retained-layer indices are listed in
Appendix~\ref{app:training-details}.

\begin{figure}[!htbp]
    \centering
    \includegraphics[width=0.9\linewidth]{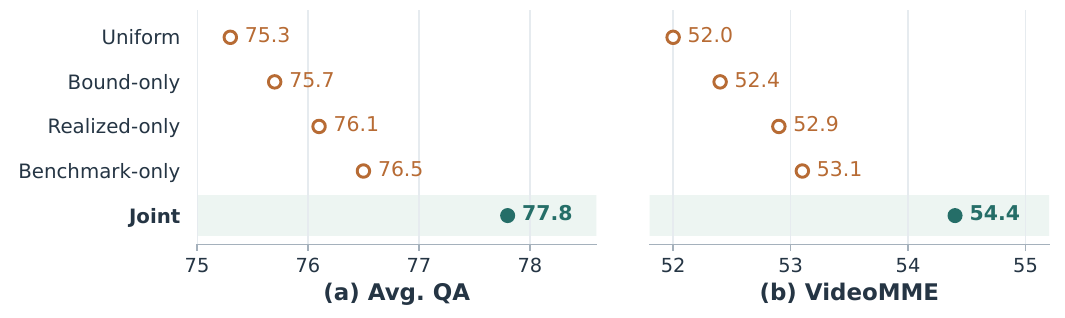}
    \vspace{-2mm}
    \caption{\textbf{Layer-selection comparison with 9/36 FA layers.}
    All selectors use direct SFT on the same 3M examples.
    (a) Avg.\ QA across ChartQA, AI2D, and MMBench;
    (b) VideoMME.}
    \label{fig:selector-controls}
\end{figure}

\begin{figure}[!htbp]
    \centering
    \includegraphics[width=0.9\linewidth]{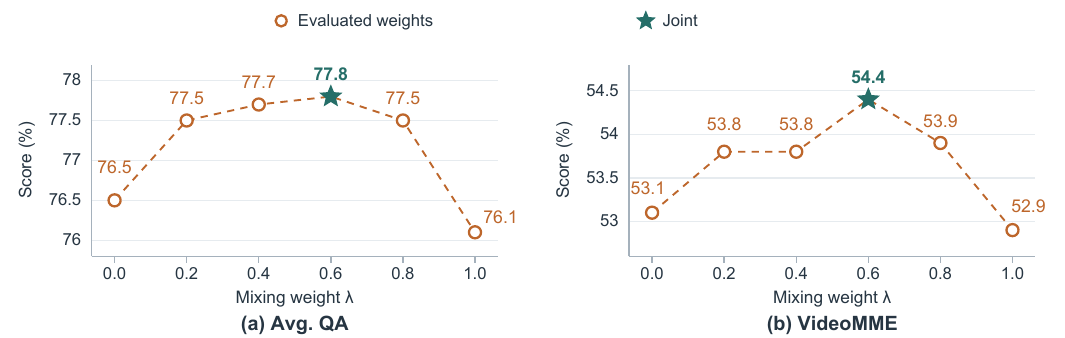}
    \vspace{-2mm}
    \caption{\textbf{Sensitivity to $\lambda$ with 9/36 FA layers.}
    (a) Avg.\ QA; (b) VideoMME. Points show measured results at six
    mixing weights; dashed lines connect the evaluated settings.
    Stars mark Joint at $\lambda=0.6$. The endpoints correspond to
    Benchmark-only ($\lambda=0$) and Realized-only ($\lambda=1$).
    All configurations use direct SFT on the same 3M examples.}
    \label{fig:lambda-sensitivity}
\end{figure}

We evaluate $\lambda\in\{0,0.2,0.4,0.6,0.8,1\}$ under the same
protocol (Figure~\ref{fig:lambda-sensitivity}). Here, $\lambda=0$
corresponds to Benchmark-only selection and $\lambda=1$ to Realized-only
selection; intermediate values combine benchmark sensitivity with
operator error. The endpoint scores are 76.5/53.1 and 76.1/52.9 in
Avg.\ QA/VideoMME, respectively, consistent with
Figure~\ref{fig:selector-controls}. Joint at $\lambda=0.6$ achieves
77.8/54.4, the highest scores among the six evaluated settings.

\subsection{Full-Attention Continued-SFT Control}
\label{app:fa-control}

To distinguish the effects of continued training from those of HLWA, we continue SFT from the released Qwen2.5-VL-3B checkpoint while retaining full attention in all 36 layers. The control uses the same 1.8M-example Stage-4 mixture, next-token prediction objective, data sampling, training budget, optimization settings, and evaluation protocol as \model, but excludes attention replacement, layer selection, and the Stage-1 and Stage-3 distillation procedures. As shown in Table~\ref{tab:fa-sft-control}, continued SFT changes MME from 2157 to 2140 and OCRBench from 797 to 801, while \model obtains 2121 and 807, respectively. These results show that continued training accounts for part of the OCRBench improvement but does not improve MME; compared with the continued-SFT control, \model further improves OCRBench by 6 points while reducing MME by 19 points. Since \model also undergoes the earlier adaptation stages, this comparison provides a matched reference rather than fully isolating the contribution of HLWA.

\begin{table}[t]
\centering
\caption{\textbf{Full-attention continued-SFT control at 3B.}}
\label{tab:fa-sft-control}
\small
\setlength{\tabcolsep}{8pt}
\begin{tabular}{@{}lcc@{}}
\toprule
Model & MME $\uparrow$ & OCRBench $\uparrow$ \\
\midrule
Released FA teacher & 2157.0 & 797 \\
FA teacher + Stage-4 SFT & 2140.0 & 801 \\
\model & 2121.0 & 807 \\
\bottomrule
\end{tabular}
\end{table}

\subsection{Frame Scaling on VideoMME}
\label{app:videomme-frame-scaling}

\begin{figure}[H]
    \centering
    \includegraphics[width=0.90\linewidth]{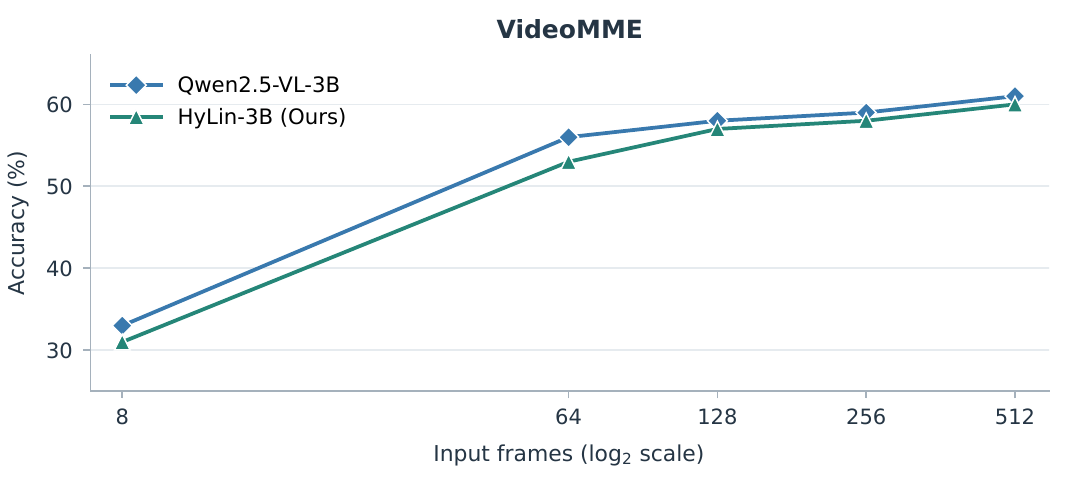}
    \caption{\textbf{Frame scaling on VideoMME.}
    Accuracy of Qwen2.5-VL-3B and \model-3B at different input frame budgets,
    evaluated on eight NVIDIA A800 GPUs. Single-GPU capacity is assessed
    separately, as described in the text.}
    \label{fig:videomme-frame-scaling}
\end{figure}

Figure~\ref{fig:videomme-frame-scaling} compares Qwen2.5-VL-3B and \model-3B
on full VideoMME (rather than a separate long-video subset) across 8, 64, 128,
256, and 512 input frames, evaluated on eight NVIDIA A800 GPUs. These curves
track QA accuracy as a function of frame budget rather than lossless visual
detail retrieval; the teacher's 512-frame accuracy point comes from this
eight-GPU run. In a separate single-GPU capacity test on one NVIDIA A800
(80\,GB), \model-3B processes 512 frames whereas Qwen2.5-VL-3B fits at 256
frames and runs out of memory (OOM) at 512 frames.

\section{Limitations and Future Work}
\label{app:limitations}

Despite the promising efficiency and task performance of \model, our current evaluation covers a limited range of model scales and training settings. In particular, the VLM experiments focus on adapting pretrained 3B and 7B models, leaving behavior at substantially larger scales and with broader training data to be established. Future work will therefore focus on scaling model capacity and training data, expanding evaluation across more diverse multimodal tasks, and examining how the quality--efficiency trade-off evolves at scale.

\newpage
\section{Qualitative Video Generation Results}
\label{sec:video_qualitative}
\begin{figure}[H]
    \centering
    \includegraphics[width=0.97\linewidth]{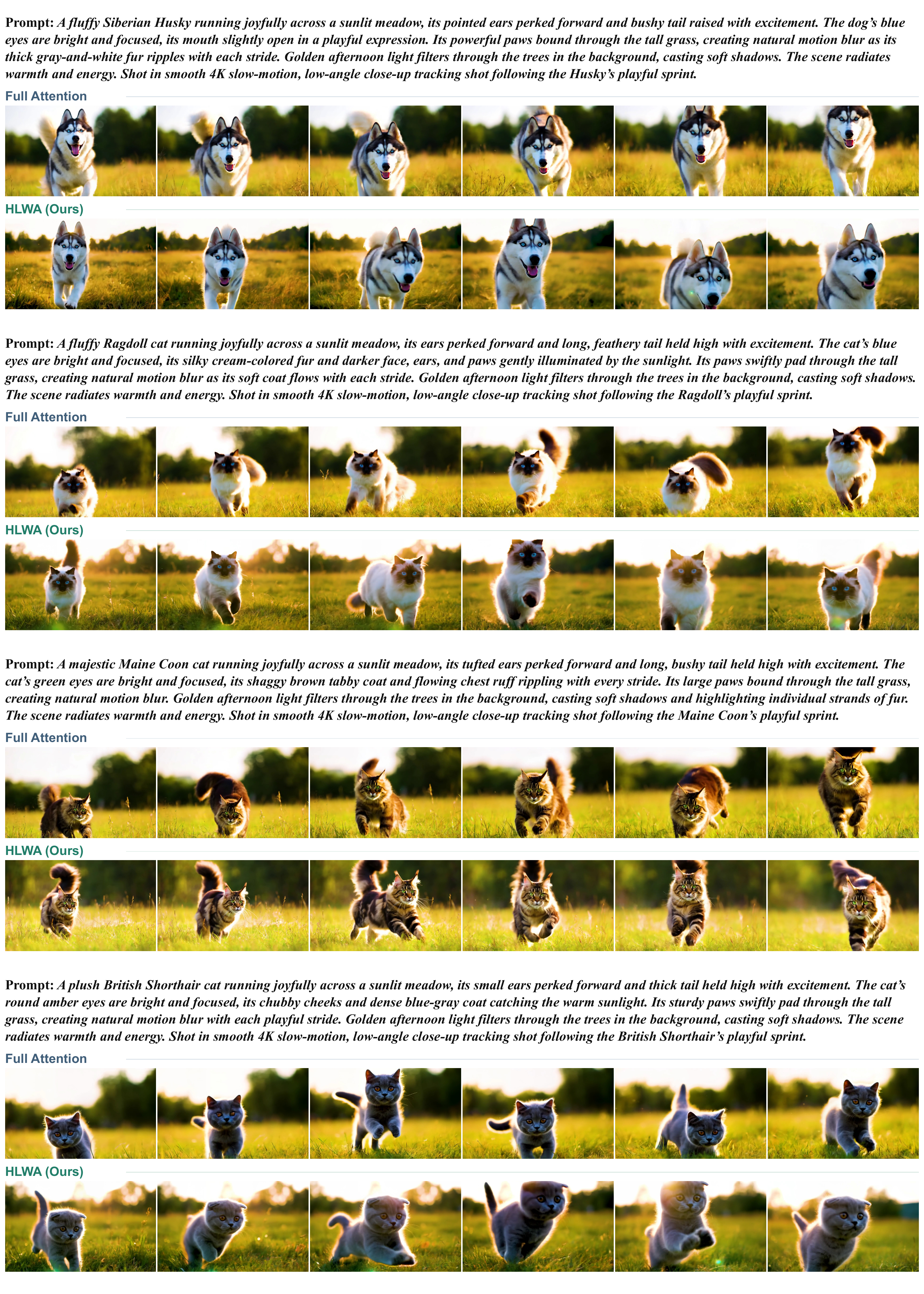}
    \caption{Visual results on HunyuanVideo-13B
    \citep{kong2024hunyuanvideo} with Full Attention (upper)
    and HLWA (ours, lower).}
    \label{fig:end_vis}
\end{figure}

We present qualitative results obtained with HunyuanVideo-13B \citep{kong2024hunyuanvideo} in Figure~\ref{fig:end_vis}, showcasing the generated video sequences across four distinct prompts describing animal motion.

\end{document}